\documentclass[letterpaper]{article}
\usepackage{aaai2027}
\usepackage[hyphens]{url}
\usepackage{graphicx}
\usepackage{natbib}
\usepackage{caption}
\usepackage{array}
\usepackage{multirow}

\usepackage{newfloat}
\usepackage{listings}
\DeclareCaptionStyle{ruled}{labelfont=normalfont,labelsep=colon,strut=off}
\usepackage{adjustbox}
\usepackage{amsmath}
\usepackage{amssymb}
\usepackage{booktabs}

\title{DAGL: Direction-Aware Global-Local Modeling for Atmospheric Temporal Super-Resolution}
\author{
Siyuan Zhang\textsuperscript{\rm 1,\rm 2}, Kenghong Lin\textsuperscript{\rm 1}, Baoquan Zhang\textsuperscript{\rm 1},\\
Shaocong Wu\textsuperscript{\rm 2}, Yaqi Liu\textsuperscript{\rm 1}, Yunming Ye\textsuperscript{\rm 1}\protect\thanks{Corresponding author.}, Zhe Wu\textsuperscript{\rm 2}
}
\affiliations{
\textsuperscript{\rm 1}Shenzhen Key Laboratory of Internet Information Collaboration,\\
Harbin Institute of Technology, Shenzhen, Shenzhen 518055, China\\
\textsuperscript{\rm 2}Peng Cheng Laboratory, Shenzhen 518055, China\\
24b951088@stu.hit.edu.cn, linkenghong@stu.hit.edu.cn, baoquanzhang@yeah.net,\\
wushc@pcl.ac.cn, liuyaqics@gmail.com, yeyunming@hit.edu.cn, wuzh02@pcl.ac.cn
}

\begin{document}

\maketitle

\begin{abstract}
Atmospheric temporal super-resolution aims to recover intermediate states from low-temporal-resolution endpoint atmospheric fields, enabling finer-grained characterization of weather evolution.
We observe that intermediate atmospheric states follow the global evolution of the atmospheric field while their local structures vary across regions in the direction of structural change and morphology.
Intermediate-state reconstruction can therefore benefit from joint global--local modeling and local interactions conditioned jointly on center--neighbor state relationships and relative directions.
However, the local interaction mechanisms of existing atmospheric temporal super-resolution methods typically do not explicitly integrate local state information and relative directions when modeling center--neighbor interactions, which may limit their ability to capture directional variations in local evolution.
Accordingly, we propose DAGL, a direction-aware global-local modeling method for atmospheric temporal super-resolution.
DAGL models overall evolution through global spectral mixing, adaptively aggregates neighborhood information from different directions through state-conditioned direction-aware local interactions, and reuses the learned directional weights to guide global-local correction, thereby reconstructing intermediate atmospheric fields.
In 6-hour endpoint-constrained reconstruction experiments on ERA5, DAGL achieves the best performance among all compared methods, reducing the normalized variable-averaged latitude-weighted RMSE by 10.5\% compared with ModAFNO.

\end{abstract}

\section{Introduction}
Due to computational, storage, and data-archiving costs, 6-hourly outputs remain common in global weather forecasting systems~\cite{bi2023panguweather,chen2023fuxi,lam2023graphcast} and long-term atmospheric data archives.
However, weather-driven downstream applications, such as heat-risk assessment, power-load forecasting, and wind-energy prediction, often require hourly or even higher-temporal-resolution trajectories of atmospheric evolution~\cite{lemke2012calculating,fallon2022understanding,amin2024weather}.
Atmospheric temporal super-resolution~\cite{vandal2021temporal,seo2023wrnet,sit2023tempnet,demiray2023efficienttempnet,leinonen2024modafno} bridges this gap by recovering intermediate states between temporally sparse fields, improving the usability of atmospheric data~\cite{hersbach2020era5,rasp2024weatherbench2} for downstream applications.

\begin{figure}[t!]
\centering
\includegraphics[width=0.95\linewidth]{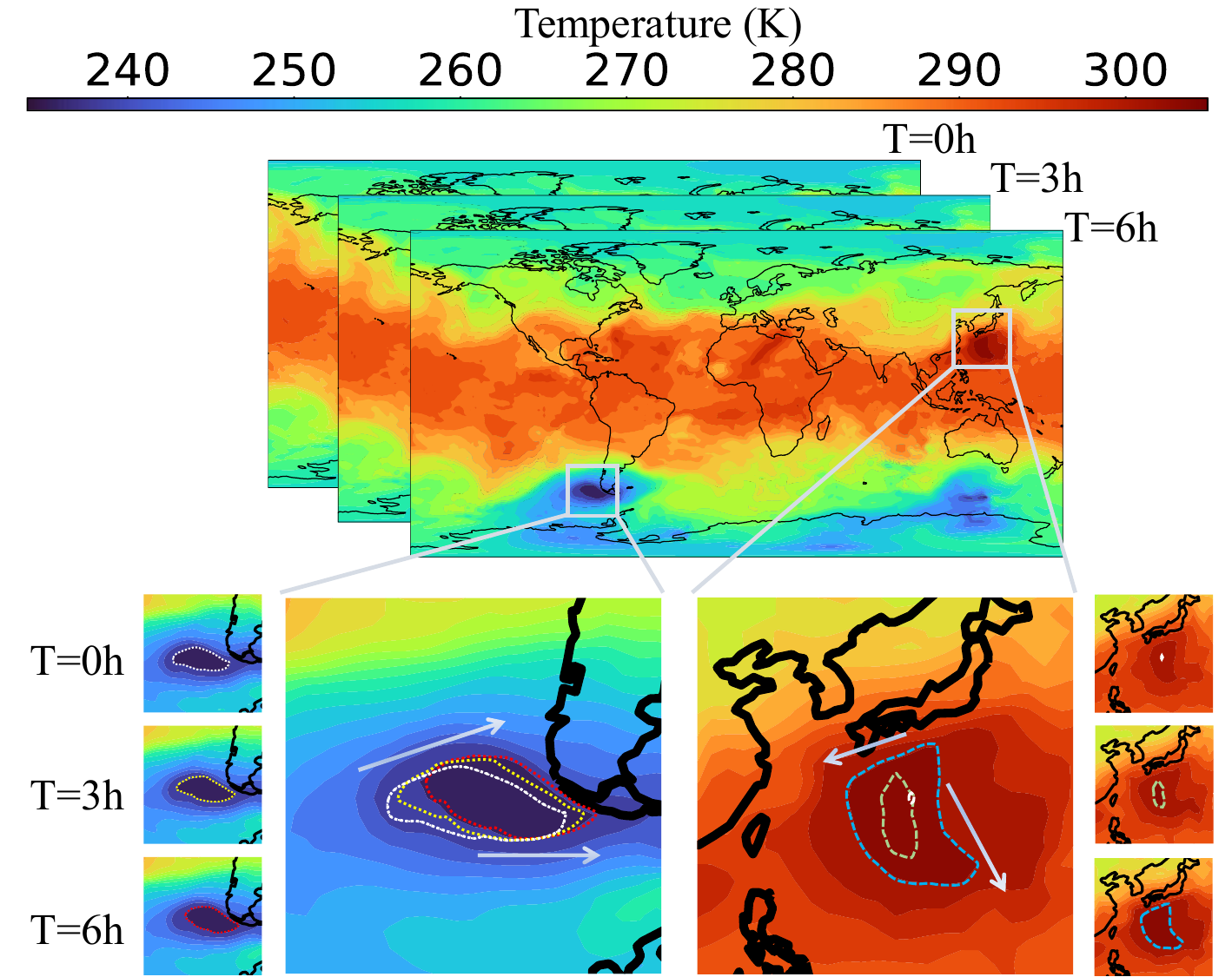}
\caption{
An example of local thermal-structure evolution in 850-hPa temperature fields.
The T850 sequence shows distinct directions of isotherm displacement and different deformation across the highlighted regions.
The white arrows indicate the primary evolution direction in this example.
}
\label{fig:t850zhanshi}
\end{figure}

Existing deep learning-based methods for atmospheric temporal super-resolution primarily recover intermediate atmospheric states using convolutional reconstruction~\cite{vandal2021temporal,seo2023wrnet,sit2023tempnet,demiray2023efficienttempnet}, frequency-domain modulation~\cite{leinonen2024modafno}, and Transformer-based modeling~\cite{zhao2025weathergfm,xiang2022stunet,wang2026emaira}.
Convolutional methods mainly focus on extracting local features through neighborhood aggregation, whereas frequency-domain and Transformer-based methods emphasize capturing global features by mixing global spectral modes or establishing cross-location associations.
Global features help model the overall field distribution and dominant evolution, while local features help preserve fine-grained information across different regions.
Jointly modeling both helps accurately reconstruct intermediate atmospheric states.
As shown in Figure~\ref{fig:t850zhanshi}, during the same overall evolution of the T850 field, local temperature structures in different regions exhibit distinct displacement directions and morphological changes.
This observation indicates that the direction of local structural evolution varies across regions.

On a regular grid, region-dependent directional differences in local structural evolution can be modeled through the varying contributions of neighboring features from different directions to the center position.
We argue that these contributions should not be estimated solely from the relationship between the center and neighboring states.
Their relative directions should also directly participate in modeling this relationship to produce state-conditioned directional weights.
Using these weights, neighborhood information from different directions in the global representation is adaptively aggregated to enhance local structural information.
On this basis, the discrepancy between the aggregated result and the global representation is further regulated to achieve direction-aware global-local collaborative modeling.

Based on the above analysis, we propose DAGL, a direction-aware global--local modeling method for endpoint-constrained atmospheric temporal super-resolution.
Specifically, the model first constructs a large-scale background representation through Fourier-domain global interaction and then explicitly models directional variations in local evolution.
The model dynamically estimates directional weights from the state responses of the center grid point and its neighbors in different directions.
These weights adaptively aggregate direction-specific neighborhood information within the global representation to enhance local structures and capture model direction-dependent local structural changes.
They are further reused to regulate the discrepancy between the global and local representations, enabling direction-aware global--local collaboration.
Consequently, DAGL reconstructs fine-grained local structures while maintaining consistency with large-scale evolution.

Our main contributions are summarized as follows:
\begin{enumerate}
\item We characterize local structural evolution in atmospheric temporal super-resolution from the perspective of directional differences and formulate intermediate-state reconstruction as direction-specific modeling of neighborhood contributions under global contextual guidance.

\item We propose DAGL, which models overall evolution through global spectral mixing and uses state-conditioned directional weights to guide local aggregation and global-local discrepancy regulation.

\item We conduct 6-hour endpoint-constrained reconstruction experiments on ERA5. DAGL achieves the best performance among the compared methods, reducing the normalized variable-averaged latitude-weighted RMSE by 10.5\% compared with ModAFNO.
\end{enumerate}

\section{Related Work}

\subsection{Atmospheric Temporal Super-Resolution}

Atmospheric temporal super-resolution aims to recover intermediate atmospheric states from temporally sparse observations, reanalysis data, or forecast products.
WR-Net, TempNet, and related methods~\cite{seo2023wrnet,vandal2021temporal,sit2023tempnet,wang2026emaira,demiray2023efficienttempnet} use optical-flow warping or convolutional reconstruction for satellite image interpolation and radar rainfall enhancement.
spateGAN-ERA5~\cite{glawion2025spategan} employs a conditional generative model to recover fine-grained precipitation fields from low-temporal-resolution inputs.
ST-MSRN~\cite{stmsrn2025} extracts multi-scale spatio-temporal features for data reconstruction.
TemDeep~\cite{temdeep2025} uses temporal consistency to learn continuous evolution from sparse observations, enabling atmospheric state recovery at arbitrary times.
ModAFNO~\cite{leinonen2024modafno} studies weather-field temporal interpolation by introducing target-time-conditioned modulation into AFNO layers, allowing frequency-domain global mixing to adapt to the target temporal position and generate hourly intermediate weather fields from two known atmospheric states.
These methods improve temporal continuity and intermediate-state reconstruction, but finely characterizing spatially varying local structural changes, such as localized displacement, boundary variation, and morphological evolution between sparsely sampled endpoint states, within the overall atmospheric evolution remains challenging.
This motivates further investigation of spatial structure modeling for atmospheric temporal super-resolution.

\subsection{Spatial Structure Modeling for Atmospheric Fields}
\begin{figure*}[t!]
\centering
\includegraphics[width=\linewidth]{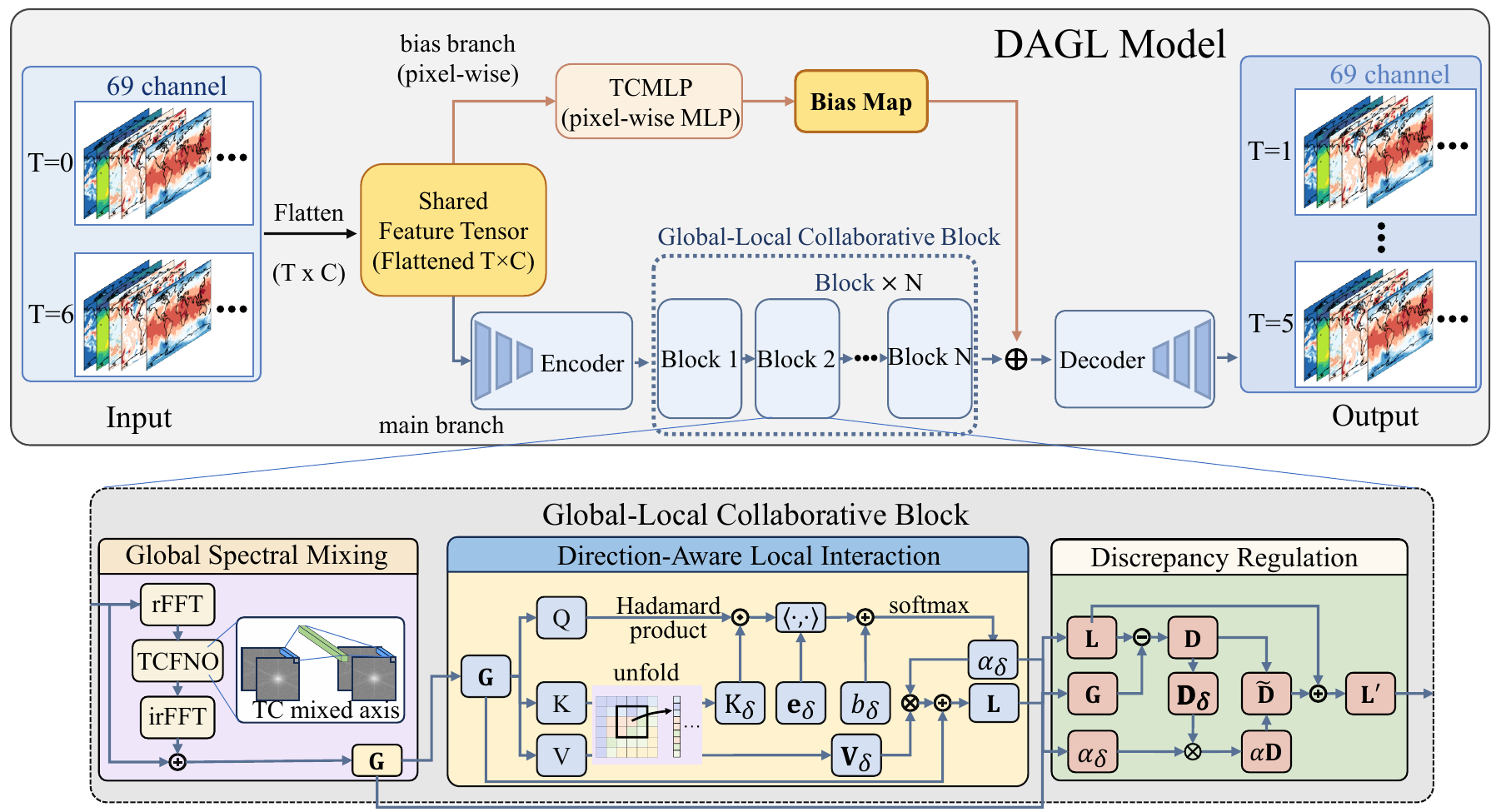}
\caption{
Overview of DAGL for endpoint-constrained atmospheric temporal super-resolution.
The two endpoint fields are concatenated along the channel dimension, and the model jointly reconstructs the $T$ missing intermediate fields using $N$ stacked GLC Blocks.
The lower panel expands one GLC Block; standard normalization, projection, and residual paths are omitted for clarity.
}
\label{fig:model}
\end{figure*}
In atmospheric tasks, spatial structure modeling aims to characterize local spatial dependencies, structural displacements, and cross-regional interactions in atmospheric fields.
NowcastNet and related models~\cite{zhang2023nowcastnet,glawion2025spategan} employ convolutional operations to model local spatial dependencies on regular grids, thereby capturing fine-scale structures in atmospheric fields.
ST-UNet~\cite{xiang2022stunet} further integrates Swin Transformer~\cite{liu2021swin} blocks with convolutional operations within a U-Net framework for forecast bias correction and temporal downscaling.
For cross-regional and global spatial relationships, GraphCast and related models~\cite{lam2023graphcast,keisler2022forecasting,gao2025oneforecast} use message passing on spherical multi-scale graphs to model geographic connectivity and cross-regional interactions.
Pangu-Weather, FuXi, and related models~\cite{bi2023panguweather,chen2023fuxi,nguyen2023climax,chen2023fengwu,zhao2025weathergfm} employ Vision Transformers to aggregate information among spatial tokens, thereby capturing long-range spatial dependencies.
FourCastNet and related models~\cite{pathak2022fourcastnet,bonev2023sfno,guibas2021afno} use Fourier neural operators for global frequency-domain mixing, capturing long-range dependencies and large-scale background structures.
Moreover, related methods from computer vision provide transferable mechanisms for spatial modeling of atmospheric fields.
Horn--Schunck, TV-L1, and UniVIP~\cite{horn1981determining,zach2007duality,jin2025univip} characterize spatial structural migration through displacement estimation and warping-based reconstruction, whereas NAT~\cite{hassani2023nat} uses content-dependent weights to distinguish the contributions of different neighborhood positions.
However, existing studies on atmospheric temporal super-resolution have not sufficiently explored how relative directions can be used to directly parameterize center-neighbor state interactions.
They also lack an effective mechanism for integrating such directional local interactions with global spatial evolution under endpoint constraints.
Motivated by these limitations, we propose a direction-aware global-local collaborative modeling approach.

\section{Method}

\subsection{Problem Definition}
We formulate atmospheric temporal super-resolution as endpoint-constrained spatiotemporal reconstruction.
Given two endpoint fields $\mathbf{X}^{s},\mathbf{X}^{e}\in\mathbb{R}^{C\times H\times W}$, the goal is to reconstruct the ground-truth intermediate sequence $\mathbf{Y}=\{\mathbf{Y}_t\}_{t=1}^{T}$, where each $\mathbf{Y}_t\in\mathbb{R}^{C\times H\times W}$ denotes the multivariate field at the $t$-th missing time step.
The reconstruction model learns the endpoint-to-sequence mapping:
\begin{equation}
\hat{\mathbf{Y}} = f_{\theta}(\mathbf{X}^{s}, \mathbf{X}^{e}),
\end{equation}
where $\hat{\mathbf{Y}}=\{\hat{\mathbf{Y}}_t\}_{t=1}^{T}$
is the reconstructed intermediate sequence corresponding to all target time steps between the endpoints.
During training, we optimize the model with the mean squared reconstruction loss
\begin{equation}
\adjustbox{max width=0.9\linewidth}{ $\displaystyle \mathcal{L}_{\mathrm{MSE}}\! =\! \frac{1}{TCHW}\!\! \sum_{t=1}^{T}\! \sum_{c=1}^{C}\! \sum_{h=1}^{H}\! \sum_{w=1}^{W}\! \left( \hat{\mathbf{Y}}_{t,c,h,w}\!\! -\!\! \mathbf{Y}_{t,c,h,w} \right)^2\!\!\!\!. $}
\end{equation}

\subsection{Overall Framework}
As illustrated in Fig.~\ref{fig:model}, DAGL reconstructs all missing intermediate atmospheric states from the starting and ending endpoint states.
Given the two endpoint inputs, the model first flattens the endpoint-time and variable dimensions into a unified representation $\mathbf{X}_{\mathrm{in}}=\operatorname{Flatten}_{t,c}(\mathbf{X}^{s},\mathbf{X}^{e})\in\mathbb{R}^{2C\times H\times W}$, which is subsequently fed into both the bias branch and the main reconstruction branch in parallel.
The bias branch independently applies a pixel-wise temporal-channel MLP (TCMLP) at each spatial position to directly model the temporal-variable relationships between the endpoint states and generate a pixel-wise bias representation.
The main reconstruction branch first extracts initial hidden features through an encoder and then progressively models the overall evolution and direction-dependent local structural changes using $N$ stacked Global-Local Collaborative (GLC) Blocks.
After all GLC Blocks have been sequentially applied, the main-branch output and the bias-branch representation are fused through element-wise addition.
The fused features are mapped by the decoder to $T\times C$ output channels and further reshaped into $T$ multivariate atmospheric fields, thereby simultaneously reconstructing all target intermediate states.
Both the encoder and decoder adopt a two-dimensional residual convolutional architecture consisting of two $3\times3$ convolutional layers, each followed by Group Normalization and a SiLU activation.
The residual connection uses an identity mapping when the input and output channel dimensions are equal and a $1\times1$ convolution otherwise.
The GLC Block is the core unit of the main reconstruction branch, and its architecture and computational process are detailed in the following subsection.

\subsection{Global-Local Collaborative Block}

Given an input hidden representation, Global Spectral Mixing first captures long-range spatial dependencies through spectral feature mixing, producing a global evolution representation.
Direction-Aware Local Interaction (DALI) then learns direction-aware weights from the state relationships between each center position and its neighbors in different directions.
These weights are used to adaptively aggregate neighborhood information and enhance local information within the global evolution representation.
The learned weights are further passed to Discrepancy Regulation, which models the discrepancy between the global evolution representation and the locally enhanced result, corrects the latter, and produces the output of the GLC Block.
This shared directional conditioning keeps local neighborhood aggregation and global--local discrepancy correction consistent within each GLC Block.

\subsubsection{Global Spectral Mixing}
Global Spectral Mixing aims to model long-range spatial dependencies and construct a global evolution representation.
Specifically, given an input hidden feature $\mathbf{X}\in\mathbb{R}^{B\times C_h\times H\times W}$, where $C_h$ denotes the hidden channel dimension, let $\mathcal{F}(\cdot)$ and $\mathcal{F}^{-1}(\cdot)$ denote the two-dimensional Fourier transform and its inverse, respectively.
We first apply $\mathcal{F}(\cdot)$ along the spatial dimensions of $\mathbf{X}$ to obtain the complex-valued frequency-domain feature $\widehat{\mathbf{X}}=\mathcal{F}(\mathbf{X})$.
We then retain all non-redundant spatial frequency components without frequency truncation and apply learnable complex-valued linear mappings shared across frequency positions to mix the channel-wise features.
The spectral mixing process is formulated as
\begin{equation}
\begin{aligned}
\widehat{\mathbf{G}} &= \mathbf{W}_2 \sigma\left( \mathbf{W}_1\widehat{\mathbf{X}}+\mathbf{b}_1 \right) +\mathbf{b}_2,\\
\mathbf{G}&=\mathcal{F}^{-1}\left(\widehat{\mathbf{G}}\right)+\phi_{\mathrm{g}}(\mathbf{X}),
\end{aligned}
\end{equation}
where $\mathbf{W}_1$, $\mathbf{W}_2$, $\mathbf{b}_1$, and $\mathbf{b}_2$ are learnable complex-valued parameters implemented with separate real and imaginary components for channel mixing at each retained frequency, $\sigma(\cdot)$ denotes the ReLU activation applied independently to the real and imaginary components, $\mathcal{F}^{-1}(\cdot)$ denotes the inverse real Fourier transform that maps the complex-valued spectrum back to the real-valued spatial domain, and $\phi_{\mathrm{g}}(\cdot)$ denotes a point-wise MLP residual mapping.
After the inverse Fourier transform, $\mathbf{G}$ is converted back to the spatial domain and used as the global evolution representation for subsequent direction-aware local interaction.

\subsubsection{Direction-Aware Local Interaction}

Direction-Aware Local Interaction (DALI) aims to explicitly integrate center--neighbor state relationships with relative directions, thereby distinguishing the contributions of neighboring states from different directions to local structure recovery.
The core idea is to use relative directions to distinguish the possible spatial interaction modes of local changes and dynamically determine the contribution strength of each direction according to the relationship between the current center and neighboring states.
This enables local information aggregation to adapt to direction-dependent evolution differences across regions.

Specifically, after obtaining the global evolution representation $\mathbf{G}$, we project it into query, key, and value features, denoted as $\mathbf{Q}$, $\mathbf{K}$, and $\mathbf{V}$, respectively.
DALI adopts a multi-head implementation, and the head index is omitted below for clarity.
For a spatial position $p$, let $\Delta_k$ denote the set of relative offsets in its $k\times k$ local neighborhood, where each $\delta\in\Delta_k$ represents a specific relative direction and $p+\delta$ denotes the neighboring position along that direction.
For each relative direction $\delta$, we first characterize the center-neighbor state relationship through the Hadamard product~\cite{zhou2021elsa,kim2021relational} between the center query $\mathbf{Q}_p$ and the neighboring key $\mathbf{K}_{p+\delta}$.
A learnable direction embedding $\mathbf{e}_{\delta}$ associated with that direction is then used to map the interaction to a direction-response score:
\begin{equation}
s_{p,\delta}=\left\langle\mathbf{Q}_p\odot\mathbf{K}_{p+\delta},\mathbf{e}_{\delta}\right\rangle+b_{\delta},
\end{equation}
where $\odot$ denotes the Hadamard product, $\langle\cdot,\cdot\rangle$ denotes the inner product over the feature dimension, and $\mathbf{e}_{\delta}$ and $b_{\delta}$ are the learnable direction embedding and direction bias associated with the relative direction $\delta$, respectively.
The interaction $\mathbf{Q}_p\odot\mathbf{K}_{p+\delta}$ varies dynamically with the current center and neighboring states, whereas $\mathbf{e}_{\delta}$ and $b_{\delta}$ are tied to a specific relative direction.
Therefore, the resulting score is jointly determined by the center state, neighboring state, and their relative direction.
The direction-response scores are then normalized within the local neighborhood to obtain state-conditioned direction-aware weights:
\begin{equation}
\alpha_{p,\delta}=\frac{\exp(s_{p,\delta})}{\sum_{\delta'\in\Delta_k}\exp(s_{p,\delta'})}.
\end{equation}
These weights are used to adaptively aggregate the neighboring value features from different directions, yielding the locally enhanced feature:
\begin{equation}
\mathbf{L}_p=\sum_{\delta\in\Delta_k}\alpha_{p,\delta}\mathbf{V}_{p+\delta}.
\end{equation}
Collecting \(\mathbf{L}_p\) over all spatial positions, followed by residual refinement, yields the locally enhanced representation \(\mathbf{L}\).
By distinguishing the contributions of neighboring states from different directions, DALI enhances local information within the global evolution representation to model direction-dependent displacement and morphological changes in local structures.
The learned direction-aware weights are further passed to Discrepancy Regulation for subsequent global--local discrepancy regulation.

\subsubsection{Discrepancy Regulation}

Discrepancy Regulation Module (DRM) aims to coordinate the state discrepancy between the global evolution representation and the locally enhanced result, allowing local structures to be enhanced using global contextual information.
DALI reorganizes local information through direction-aware neighborhood aggregation.
However, this process may cause the locally enhanced result to deviate from the overall state encoded in the global evolution representation.
To address this issue, DRM explicitly models the discrepancy between them and reuses the direction-aware weights learned by DALI to regulate the discrepancy information.
This allows the correction process to follow the same directional relations used for local structure enhancement.

Specifically, given the global evolution representation $\mathbf{G}$, the locally enhanced result $\mathbf{L}$, and the direction-aware weights $\alpha$, we first compute their state discrepancy as $\mathbf{D}=\mathbf{G}-\mathbf{L}$.
Here, $\mathbf{D}$ represents the information that still requires correction from the global evolution representation after local enhancement.
The direction-aware weights are then used to aggregate the neighborhood discrepancies at each position $p$, yielding the direction-regulated discrepancy:
\begin{equation}
(\alpha\mathbf{D})_p=\sum_{\delta\in\Delta_k}\alpha_{p,\delta}\mathbf{D}_{p+\delta}.
\end{equation}
Here, $\mathbf{D}_p$ preserves the state discrepancy at the current position, while $(\alpha\mathbf{D})_p$ gathers the corresponding correction information according to the state relationships between the center position and its neighbors in different directions.
Since the same direction-aware weights are used for both local information enhancement and discrepancy regulation, the resulting correction information remains consistent with the direction-dependent local changes modeled by DALI.
We then adaptively balance the discrepancy at the current position and the direction-regulated neighborhood discrepancy to obtain the regulated discrepancy:
\begin{equation}
\widetilde{\mathbf{D}}_p=(1-\rho)\mathbf{D}_p +\rho(\alpha\mathbf{D})_p,
\end{equation}
where $\rho=\operatorname{sigmoid}(\bar{\rho})$, with $\bar{\rho}$ denoting an unconstrained learnable parameter.
Finally, the regulated discrepancy is processed by a lightweight point-wise mapping and injected into the locally enhanced result as correction information:
\begin{equation}
\mathbf{L}'_p=\phi_{\mathrm{l}}(\mathbf{L}_p)+\gamma\psi(\widetilde{\mathbf{D}}_p).
\end{equation}
Here, $\phi_{\mathrm{l}}(\cdot)$ denotes a point-wise MLP applied to the locally enhanced result, $\psi(\cdot)$ denotes a point-wise mapping composed of two $1\times1$ convolutional layers with a GELU activation, and $\gamma$ is a learnable scaling coefficient.
The resulting $\mathbf{L}'$ incorporates global contextual information while preserving local structural information, and is further refined through the block residual pathway to produce the GLC Block output.

\section{Experiments}

We systematically evaluate the proposed method on the widely used ERA5 multivariate atmospheric reanalysis dataset.
The experiments are organized around overall quantitative comparison, comparison across different intermediate time steps, and ablation studies on key modules, providing a comprehensive validation of the effectiveness of our method for endpoint-constrained atmospheric temporal super-resolution.

\subsection{Experimental Setup}

\begin{table*}[t!]
\centering
\small
\setlength{\tabcolsep}{1.5pt}

\begin{tabular}{@{} >{\centering\arraybackslash}p{0.112\textwidth} >{\centering\arraybackslash}m{0.13\textwidth} >{\centering\arraybackslash}p{0.085\textwidth} >{\centering\arraybackslash}p{0.0873\textwidth} >{\centering\arraybackslash}p{0.085\textwidth} >{\centering\arraybackslash}p{0.085\textwidth} >{\centering\arraybackslash}p{0.085\textwidth} >{\centering\arraybackslash}p{0.085\textwidth} >{\centering\arraybackslash}p{0.090\textwidth} >{\centering\arraybackslash}p{0.085\textwidth} @{}}
\toprule
\textit{\shortstack{Baseline\\category}} & \raisebox{0.5\baselineskip}{Method} & \shortstack{MSE$\downarrow$\\(all vars.)} & \shortstack{Lat-RMSE$\downarrow$\\(all vars.)} & \shortstack{U850 (3h)$\downarrow$\\(m/s)} & \shortstack{V850 (3h)$\downarrow$\\(m/s)} & \shortstack{T850 (3h)$\downarrow$\\($^\circ$C)} & \shortstack{Q700 (3h)$\downarrow$\\(g/kg)} & \shortstack{MSLP (3h)$\downarrow$\\(Pa)} & \shortstack{T2M (3h)$\downarrow$\\($^\circ$C)} \\
\midrule
\multirow[c]{4}{=}{\centering\itshape \shortstack{Classical frame\\interpolation\\baselines}} & Smoothstep & 7.8e-3 & 0.0914 & 1.101 & 0.952 & 0.475 & 0.327 & 82.3 & 0.803 \\
& Linear & 7.6e-3 & 0.0905 & 1.101 & 0.952 & 0.475 & 0.327 & 82.3 & 0.803 \\
& Horn-Schunck & 7.0e-3 & 0.0867 & 1.019 & 0.923 & 0.462 & 0.310 & 81.6 & 0.813 \\
& TV-L1 & 6.9e-3 & 0.0873 & 1.013 & 0.923 & 0.470 & 0.342 & 82.7 & 0.879 \\
\midrule
\multirow[c]{4}{=}{\centering\itshape \shortstack{Generic\\reconstruction\\baselines}} & U-Net & 3.90e-3 & 0.0654 & 0.589 & 0.631 & 0.498 & 0.231 & 47.3 & 0.653 \\
& SimVP & 2.02e-3 & 0.0483 & 0.468 & 0.488 & 0.350 & 0.190 & 26.6 & 0.473 \\
& SwinIR & 1.43e-3 & 0.0401 & 0.397 & 0.413 & 0.290 & 0.155 & 28.4 & 0.466 \\
& UniVIP & 2.42e-3 & 0.0524 & 0.532 & 0.559 & 0.373 & 0.213 & 29.6 & 0.566 \\
\midrule
\multirow[c]{6}{=}{\centering\itshape \shortstack{Weather-\\oriented\\baselines}} & GeoFAR & 2.49e-3 & 0.0530 & 0.532 & 0.559 & 0.383 & 0.210 & 33.4 & 0.502 \\
& GraphCast & 1.22e-3 & 0.0376 & 0.365 & 0.377 & 0.266 & 0.148 & 23.0 & 0.429\\
& Pangu-Weather & 1.31e-3 & 0.0394 & 0.397 & 0.410 & 0.266 & 0.146 & 30.4 & 0.428\\
& DSFNO & 4.11e-3 & 0.0670 & 0.618 & 0.641 & 0.555 & 0.234 & 41.2 & 0.680 \\
& ModAFNO & 1.06e-3 & 0.0351 & 0.350 & 0.360 & 0.236 & 0.142 & 20.0 & \textbf{0.378} \\
& Ours & \textbf{8.48e-4} & \textbf{0.0314} & \textbf{0.302} & \textbf{0.312} & \textbf{0.210} & \textbf{0.125} & \textbf{18.8} & 0.395 \\
\bottomrule
\end{tabular}

\caption{Quantitative comparison on the ERA5 test set.
MSE and Lat-RMSE are computed on normalized variables and aggregated over all
test samples and reconstructed intermediate steps, while variable-level errors
are reported at the 3 h step in the units shown.
Best results are highlighted in bold.}
\label{tab:main_comparison}
\end{table*}

\begin{figure*}[t!]
\centering
\includegraphics[width=0.9\linewidth]{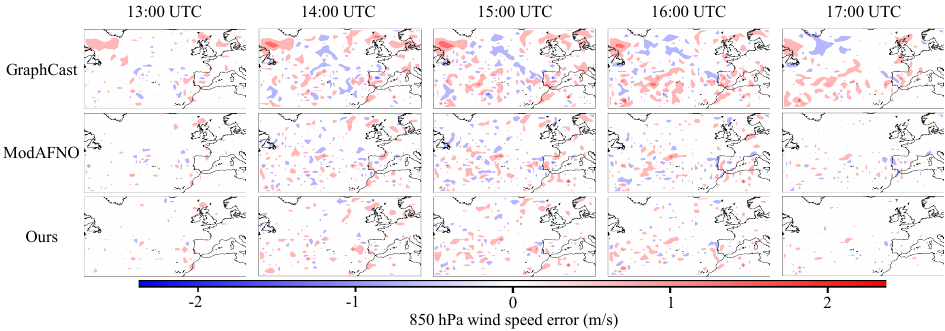}
\caption{
Qualitative comparison of 850-hPa wind speed reconstruction errors during Storm Dennis.
Columns correspond to consecutive intermediate times from 13:00 to 17:00 UTC on 14 February 2020, and rows show different methods.
The color indicates GT$-$Pred wind speed error in m/s, where values closer to zero indicate more accurate reconstruction.}
\label{fig:qualitative_main}
\end{figure*}

\paragraph{Dataset and task setting.}
We conduct five-step hourly reconstruction between 6-hour endpoints on the ERA5 multivariate atmospheric reanalysis dataset, using data from 2008--2018, 2019, and 2020 for training, validation, and testing, respectively.
The data are provided on a global $1.5^\circ$ grid and contain 69 channels, comprising five pressure-level variables at 13 levels and four near-surface variables.
Each channel is standardized using the mean and standard deviation computed from the training set.
Further dataset details are provided in the Appendix.
\paragraph{Compared methods.}
Because only a limited number of methods are specifically designed for endpoint-constrained atmospheric temporal super-resolution, we compare our method with three categories of representative baselines: classical interpolation methods~\cite{horn1981determining,zach2007duality}, generic reconstruction methods~\cite{ronneberger2015unet,gao2022simvp,liang2021swinir,jin2025univip}, and atmospheric field modeling methods~\cite{xu2026geofar,lam2023graphcast,bi2023panguweather,dsfno,leinonen2024modafno}.
Detailed hyperparameter settings for all models are provided in the Appendix.

\paragraph{Evaluation metrics.}
We use MSE and latitude-weighted RMSE (Lat-RMSE) to evaluate reconstruction performance, and further report variable-wise and time-step-wise Lat-RMSE.
Latitude weighting accounts for the unequal physical areas represented by latitude-longitude grid cells.
Lower values indicate better performance, and more detailed definitions are provided in the Appendix.

\paragraph{Implementation details.}
All learnable models are trained from scratch with the same random seed and follow the same training, validation, and test splits.
For fair optimization, all learnable models are trained with the same MSE loss, while latitude-weighted RMSE is used only for evaluation to account for the area variation of latitude-longitude grids.
For ModAFNO, each endpoint pair contributes five separate training samples, one per target hour.
These samples are shuffled and fully covered in every epoch, giving all target hours equal exposure.
We use the AdamW optimizer with $\beta_1=0.9$, $\beta_2=0.95$, and a weight decay of 0.1, together with warmup and cosine learning rate decay.
The initial learning rate is set to $3\times10^{-4}$, the batch size is set to 16, and all models are trained for 30 epochs.
All learnable models reach stable validation performance within 30 epochs.
For each method, we report the test performance of the checkpoint with the lowest validation MSE.
Detailed architecture configurations, baseline-specific implementation settings, hardware details, and additional reproducibility information are reported in the Appendix.

\subsection{Comparison with Other Methods}

\begin{figure}[h!]
\centering
\includegraphics[width=\columnwidth]{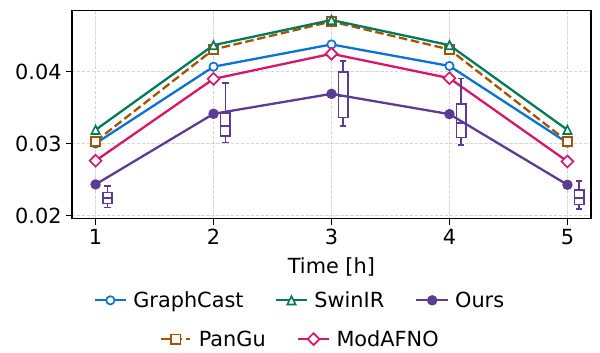}
\caption{
Per-time-step latitude-weighted RMSE of different methods across the five intermediate reconstruction times between two 6 h endpoint observations.
The RMSE is computed on normalized variables and averaged over all evaluated atmospheric variables.
For our method, boxes show the median, 30th–70th percentile range, and 17th–83rd percentile range over test samples.
}
\label{fig:per_timestep_metrics}
\end{figure}

Table~\ref{tab:main_comparison} reports the quantitative comparison of different methods on the ERA5 test set.
MSE and latitude-weighted RMSE are computed on normalized variables and averaged over all test samples, evaluated variables, and reconstructed intermediate time steps to measure overall reconstruction accuracy.
Variable-level errors are reported at the 3 h intermediate step, because this time step is farthest from the two 6 h endpoint observations and therefore better reflects the reconstruction ability at the most challenging intermediate position.
At the 3 h midpoint, Smoothstep and linear interpolation are equivalent.
The selected variables are important meteorological variables for representing atmospheric states and are used to further evaluate reconstruction accuracy on key variables.
DAGL achieves the best aggregate performance, reducing MSE and Lat-RMSE over the strongest baseline ModAFNO by 20.0\% and 10.5\%, respectively, while attaining the lowest variable-level Lat-RMSE in 313 of 345 channel--time combinations detailed in the Appendix.
Since all variables and target times are jointly optimized under a shared MSE objective, small performance trade-offs may arise across individual channels.

To further compare the ability of different methods to reconstruct continuous evolution, Fig.~\ref{fig:qualitative_main} visualizes the 850-hPa wind speed error maps during Storm Dennis at multiple consecutive intermediate time steps between the same pair of endpoint observations for direct comparison .
Compared with the baselines, our method produces lower errors under the extreme-weather conditions of Storm Dennis, indicating more accurate recovery of low-level wind fields in this severe storm case.

In addition, we further analyze the reconstruction error at each intermediate time step within the same time interval.
Fig.~\ref{fig:per_timestep_metrics} shows the RMSE corresponding to each reconstructed time step, which is used to compare the reconstruction performance of different methods at multiple temporal super-resolution positions.
The box plots for our method further summarize sample-wise variability using the median, the 30th–70th percentile range, and the 17th–83rd percentile range.
As shown, our method maintains lower errors across multiple intermediate time steps, indicating that it not only achieves advantages in the overall averaged results, but also stably recovers intermediate atmospheric states throughout the entire time interval.

\subsection{Case Analysis}

\begin{figure}[t!]
\centering
\includegraphics[width=\columnwidth]{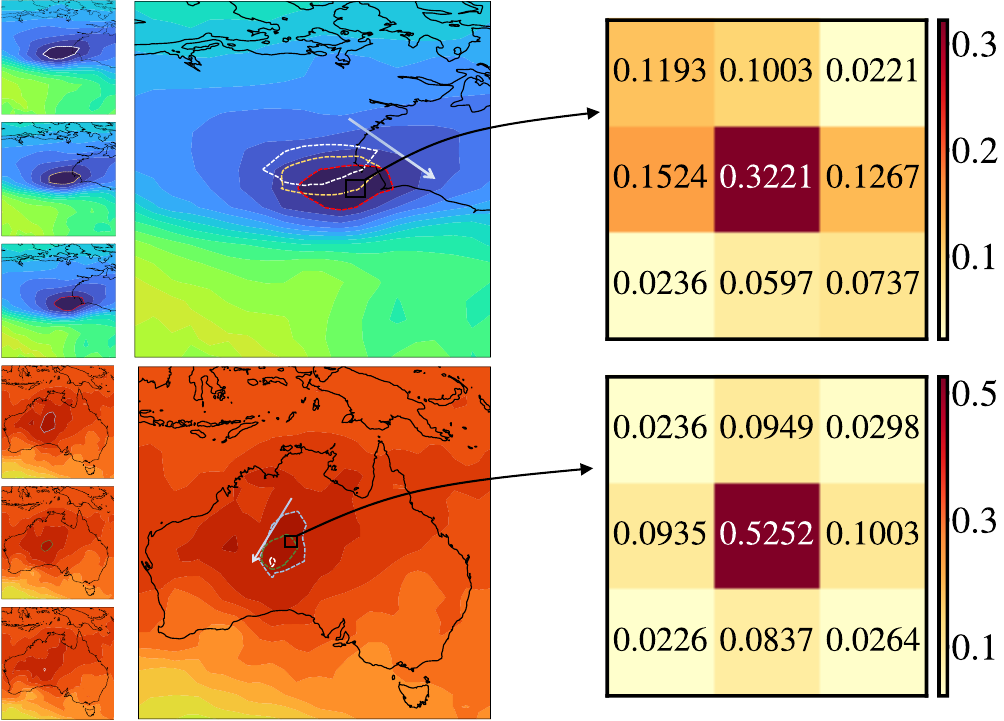}
\caption{Local structure evolution in T850 fields and normalized DALI neighborhood aggregation weights averaged across all GLC Blocks and attention heads. The arrows indicate the visually observed directions of contour changes.}
\label{fig:attention_visualization}
\end{figure}

To further analyze the effect of local directional modeling, we select representative cases with clear directional changes in contour patterns and morphological changes for visualization.
Figure~\ref{fig:attention_visualization} shows the evolution of local meteorological structures and the DALI aggregation weights across different neighborhoods.
For visualization, the weights are averaged across all GLC Blocks and attention heads.
The high-weight neighborhoods visually correspond well to the local contour changes.
In addition to the center position, the neighborhood weights exhibit source preferences associated with structural evolution.
For example, when the contour pattern changes toward the lower right,
the averaged weights suggest that the model tends to draw more information from the upper-left neighborhood instead of aggregating all neighborhoods uniformly.
These observations suggest that DALI adaptively distinguishes the information contributions of different neighborhood directions according to the local state.

\subsection{Ablation Studies}

We analyze the contribution of each component, as shown in Table~\ref{tab:ablation}.
Both FNO-only and DALI-only underperform the combined models, demonstrating the complementarity of global spectral modeling and local interaction.
Under the same FNO backbone, we replace DALI with standard convolution (Conv), input-adaptive dynamic convolution (DynConv~\cite{chen2020dynamic}), shifted-window self-attention (SwinSA~\cite{liu2021swin}), and neighborhood attention (NAT~\cite{hassani2023nat}).
All local-interaction variants use the same \(3\times3\) spatial support as DALI to ensure a fair comparison.
Among these variants, FNO + DALI achieves the best performance, indicating that its improvement does not merely result from introducing local aggregation, but from explicitly modeling direction-dependent center--neighbor relations within the same local neighborhood.
On this basis, DRM (Uniform) aggregates neighborhood discrepancies using uniform weights and further reduces the errors compared with FNO + DALI, validating the effectiveness of discrepancy regulation.
The full model reuses the direction-aware weights learned by DALI and achieves the best overall results, indicating that direction-aware discrepancy regulation is more effective than direction-agnostic uniform aggregation.
Overall, these components are complementary and jointly improve atmospheric temporal super-resolution.

\begin{table}[t]
\centering
\small
\setlength{\tabcolsep}{1.8pt}
\begin{tabular}{@{} >{\centering\arraybackslash}m{0.29\columnwidth} >{\centering\arraybackslash}m{0.29\columnwidth} >{\centering\arraybackslash}m{0.12\columnwidth} >{\centering\arraybackslash}m{0.21\columnwidth}@{}}
\toprule
\textbf{Ablation category} & Method & MSE $\downarrow$ & Lat-RMSE $\downarrow$ \\
\midrule
\multirow[c]{2}{=}{\centering\itshape \shortstack{Global--local\\components}} & FNO only & 1.03e-3 & 0.0346 \\
& DALI only & 1.05e-3 & 0.0346 \\
\midrule
\multirow[c]{5}{=}{\centering\itshape \shortstack{Local\\interaction\\designs}} & FNO + NAT & 1.00e-3 & 0.0342 \\
& FNO + Conv & 9.89e-4 & 0.0341 \\
& FNO + DynConv & 9.75e-4 & 0.0337 \\
& FNO + SwinSA & 9.40e-4 & 0.0332 \\
& FNO + DALI & 8.96e-4 & 0.0325 \\
\midrule
\multirow[c]{2}{=}{\centering\itshape \shortstack{Discrepancy\\regulation}} & DRM (Uniform) & 8.87e-4 & 0.0323 \\
& \textbf{Full model} & \textbf{8.48e-4} & \textbf{0.0314} \\
\bottomrule
\end{tabular}
\caption{Ablation results of different model variants.}
\label{tab:ablation}
\end{table}

\section{Conclusion}

We propose DAGL, a global-local collaborative model for endpoint-constrained atmospheric temporal super-resolution.
It combines global spectral mixing, direction-aware local interaction, and discrepancy regulation
to reconstruct intermediate atmospheric states.
Experiments on ERA5 show that DAGL outperforms existing methods under the 6-hour endpoint-constrained setting, with ablations verifying the effectiveness of its key components.
The model is trained for a fixed endpoint interval and output length.
Future work will explore more flexible temporal settings, higher-resolution grids, and multi-source atmospheric data.

\section*{Acknowledgments}
This work was supported in part by the National Key R\&D Program of China under Grant No. 2026YFE0123500; the major project of Peng Cheng Laboratory under Grant No. PCL2025A14; the Joint Funds of the National Natural Science Foundation of China under Grant No. U26A2032; the Shenzhen Science and Technology Program under Grant Nos.
ZDCYKCX20250901092700001 and KCXFZ20240903093006009;
the National Natural Science Foundation of China under Grant Nos. 62272130, 62376072, 62502120, and 62302127;
the Civil Aerospace Preliminary Research Project under Grant No. D010404;
and the Shenzhen Science and Technology Program under Grant No. SYSPG20241211173609009.
\bibliography{aaai2027}

\end{document}


\maketitle

\section{Dataset and Preprocessing Details}

\subsection{Dataset Selection and Data Source}
We conduct all experiments on the ERA5 atmospheric reanalysis dataset~\etalparencite{Hersbach}{hersbach2020era5}, using the globally gridded hourly fields distributed through WeatherBench2~\etalparencite{Rasp}{rasp2024weatherbench2}.
ERA5 provides temporally continuous and physically consistent multivariate atmospheric states over a long period, while WeatherBench2 offers a standardized data representation for learning and evaluating global weather models.
These properties make the dataset suitable for endpoint-constrained temporal super-resolution: hourly ERA5 records provide the ground-truth intermediate states between observations sampled at a 6-hour interval, and all evaluated variables are defined on the same spatial grid.
The study uses only this existing, publicly available dataset and does not introduce any new or proprietary data.

\subsection{Atmospheric Variables}
Table~\ref{tab:atmospheric_variables} summarizes the atmospheric variables and data coverage used in this study.
\begin{table}[htbp]
\centering
\caption{Atmospheric variables and data configuration.}
\label{tab:atmospheric_variables}
\small
\setlength{\tabcolsep}{4pt}
\resizebox{\textwidth}{!}{%
\begin{tabular}{lccccc}
\toprule
\shortstack{Variable\\name} & Layers & \shortstack{Spatial\\resolution} & $\Delta t$ & \shortstack{Lat--lon\\range} & Time \\
\midrule
Geopotential (Z)                     & 13 & $1.5^\circ$ & 1~h & $90^\circ$S--$180^\circ$W $\sim$ $90^\circ$N--$180^\circ$E & 2008--2020 \\
Specific humidity (Q)                & 13 & $1.5^\circ$ & 1~h & $90^\circ$S--$180^\circ$W $\sim$ $90^\circ$N--$180^\circ$E & 2008--2020 \\
Temperature (T)                      & 13 & $1.5^\circ$ & 1~h & $90^\circ$S--$180^\circ$W $\sim$ $90^\circ$N--$180^\circ$E & 2008--2020 \\
U component of wind (U)              & 13 & $1.5^\circ$ & 1~h & $90^\circ$S--$180^\circ$W $\sim$ $90^\circ$N--$180^\circ$E & 2008--2020 \\
V component of wind (V)              & 13 & $1.5^\circ$ & 1~h & $90^\circ$S--$180^\circ$W $\sim$ $90^\circ$N--$180^\circ$E & 2008--2020 \\
10-metre U wind component (U10M)     & 1  & $1.5^\circ$ & 1~h & $90^\circ$S--$180^\circ$W $\sim$ $90^\circ$N--$180^\circ$E & 2008--2020 \\
10-metre V wind component (V10M)     & 1  & $1.5^\circ$ & 1~h & $90^\circ$S--$180^\circ$W $\sim$ $90^\circ$N--$180^\circ$E & 2008--2020 \\
2-metre temperature (T2M)            & 1  & $1.5^\circ$ & 1~h & $90^\circ$S--$180^\circ$W $\sim$ $90^\circ$N--$180^\circ$E & 2008--2020 \\
Mean sea-level pressure (MSLP)       & 1  & $1.5^\circ$ & 1~h & $90^\circ$S--$180^\circ$W $\sim$ $90^\circ$N--$180^\circ$E & 2008--2020 \\
\bottomrule
\end{tabular}%
}
\end{table}
The five pressure-level variables each contain 13 vertical layers, while the four near-surface variables are single-layer fields. Stacking all fields along the channel dimension therefore gives $C=5\times13+4=69$ channels per atmospheric state.
For training and normalized aggregate evaluation, each channel is standardized independently using its mean and standard deviation computed from the training split.
The same training statistics are applied to the validation and test splits.
\subsection{Task and Data Split}
We use ERA5 records from 2008--2018 for training, 2019 for validation, and 2020 for testing.
For an endpoint pair beginning at time $\tau$, the model receives the atmospheric states at $\tau$ and $\tau+6$~h and reconstructs the five missing hourly states at $\tau+1$~h, $\tau+2$~h, $\tau+3$~h, $\tau+4$~h, and $\tau+5$~h.
Accordingly, the two endpoint fields form an input in $\mathbb{R}^{2\times C\times H\times W}$, and the reconstruction target is a sequence in $\mathbb{R}^{5\times C\times H\times W}$, where $C=69$ and $H\times W$ denotes the common latitude--longitude grid.
The validation split is used for checkpoint selection according to validation MSE, and the held-out 2020 split is used only for final evaluation.
All compared methods use the same variables, year-based split, endpoint interval, target times, normalization statistics, and evaluation samples.

\section{Model Implementations}
For all learnable baselines except ModAFNO, we retain the principal modeling backbone and modify only the input and output projections to match the endpoint-constrained reconstruction task. The two endpoint states are concatenated along the channel dimension, and the model produces all five intermediate hourly states in a single forward pass. ModAFNO retains its original target-time-conditioned formulation and generates each intermediate state separately. Unless noted otherwise, models are trained from scratch using the common optimization protocol described in Section~\ref{sec:training_details}.

\subsection{Classical Interpolation Baselines}
\noindent\textbf{Linear interpolation.}
For a normalized target time $r\in[0,1]$, linear interpolation computes the intermediate state as $(1-r)\mathbf{X}_0+r\mathbf{X}_1$ independently for every atmospheric channel and grid point.

\noindent\textbf{Smoothstep.}
Smoothstep replaces the linear temporal coefficient with $s(r)=3r^2-2r^3$, producing $(1-s(r))\mathbf{X}_0+s(r)\mathbf{X}_1$. This preserves the two endpoint values while imposing zero temporal slope at both endpoints.

\noindent\textbf{Horn--Schunck.}
Horn--Schunck~\etalparencite{Horn}{horn1981determining} estimates a dense displacement field by combining a brightness-constancy objective with global smoothness regularization. Intermediate fields are obtained by temporally scaling the estimated motion and warping the endpoint fields.

\noindent\textbf{TV--L1.}
TV--L1~\etalparencite{Zach}{zach2007duality} estimates dense motion using an $L_1$ data term and total-variation regularization, providing greater robustness to local deviations from the brightness-constancy assumption. The resulting motion field is used for endpoint warping at each target time.

\subsection{Generic Reconstruction Baselines}
\noindent\textbf{U-Net.}
U-Net~\etalparencite{Ronneberger}{ronneberger2015unet} uses a convolutional encoder--decoder with skip connections between corresponding spatial scales. We replace its input and output projections for the 69-channel atmospheric states while retaining the encoder, decoder, and skip-connection structure.

\noindent\textbf{SimVP.}
SimVP~\etalparencite{Gao}{gao2022simvp} separates spatial encoding and decoding from latent spatiotemporal translation. The adapted model encodes the two endpoint fields, transforms their latent representation, and decodes the five target states jointly.

\noindent\textbf{SwinIR.}
SwinIR~\etalparencite{Liang}{liang2021swinir} performs reconstruction with residual Swin Transformer blocks and shifted-window self-attention. Its shallow input and final reconstruction layers are modified for the endpoint input and multi-time-step atmospheric output.

\noindent\textbf{uniVIP.}
uniVIP~\etalparencite{Jin}{jin2025unified} extends a forward-warping frame interpolation backbone to unified arbitrary-time interpolation and prediction by conditioning the synthesis process on the target time and task type. We use its interpolation formulation and adapt the input and output interfaces to the atmospheric channel configuration while retaining its core feature extraction, motion estimation, and synthesis modules.

\subsection{Weather-Oriented Baselines}
\noindent\textbf{GeoFAR.}
GeoFAR~\etalparencite{Xu}{xu2026geofar} combines geography-informed processing with frequency-aware feature modeling for climate-field reconstruction. We retain its principal backbone and adapt its boundary projections to the temporal reconstruction setting.

\noindent\textbf{GraphCast.}
GraphCast~\etalparencite{Lam}{lam2023graphcast} represents global atmospheric interactions through message passing on a multiscale spherical mesh. The adapted implementation maps the endpoint fields to its latent graph representation and decodes the five reconstructed states on the latitude--longitude grid.

\noindent\textbf{Pangu-Weather.}
Pangu-Weather~\etalparencite{Bi}{bi2023panguweather} uses three-dimensional Earth-specific Transformer blocks to model interactions among atmospheric variables, vertical levels, and spatial locations. We preserve the principal Transformer backbone and modify the task-specific input and output projections.

\noindent\textbf{DSFNO.}
DSFNO~\etalparencite{Yang}{dsfno} uses spherical Fourier neural operators to model global climate fields in the spectral domain. For temporal reconstruction, its spatial spectral backbone is retained and its input and output interfaces are adapted to the endpoint-to-intermediate mapping.

\noindent\textbf{ModAFNO.}
ModAFNO~\etalparencite{Leinonen}{leinonen2024modafno} introduces target-time-conditioned modulation into adaptive Fourier neural operator blocks. Given the two endpoint states and a target-time encoding, it predicts one intermediate state at a time; the procedure is repeated for all five target hours.

\subsection{Model-Specific Hyperparameters}
Table~\ref{tab:model_hyperparameters} lists the model-specific settings required for reproduction. ``None'' denotes a parameter-free baseline.

\begin{table}[htbp]
\centering
\caption{Model-specific implementation settings.}
\label{tab:model_hyperparameters}
\small
\renewcommand{\arraystretch}{1.15}
\begin{tabular}{@{}p{0.15\textwidth}p{0.73\textwidth}@{}}
\toprule
Method & Model-specific hyperparameters \\
\midrule
Linear & None \\
Smoothstep & Parameter-free; cubic temporal weight $s(r)=3r^2-2r^3$ \\
Horn--Schunck & Smoothness weight $\alpha$: 1.0; pyramid levels: 1 (single scale); solver iterations: 200; bidirectional endpoint warping with bilinear sampling \\
TV--L1 & Data weight $\lambda$: 0.15; tightness $\theta$: 0.3; time step $\tau$: 0.25; pyramid levels: 4 (scale factor: 0.5); warps per level: 3; iterations per warp: 30 \\
\midrule
U-Net & Base channels: 256; channel multipliers: $(1,2,4,8)$; encoder levels/decoder stages: $4/3$; one DoubleConv per stage (two $3\times3$ convolutions) \\
SimVP & Spatial/temporal hidden dimensions: $128/512$; spatial stages $N_S$: 4; translator depth $N_T$: 8; Inception kernels: $(3,5,7,11)$; groups: 8 \\
SwinIR & Embedding dimension: 256; residual Swin Transformer groups: 4; Swin blocks per group: 3; attention heads: $(4,4,4,4)$; window size: $1\times2$; MLP ratio: 4 \\
uniVIP & Model variant: uniVIP-B; feature-pyramid/synthesis channels: $(96,128,256)$; motion channels: $(320,256,224,192,128)$; pyramid levels: 3; correlation window: $9\times9$ \\
\midrule
GeoFAR & Embedding dimension: 128; encoder/decoder depths: $8/2$; attention heads: 4; Fourier/spherical-harmonic coefficients: $64/64$; learned positional embedding: enabled; orography: not used \\
GraphCast & Latent dimension: 512; icosahedral mesh refinement level: 5 (10,242 mesh nodes); mesh-to-mesh message-passing steps: 16; edge-feature dimension: 512; activation: SiLU \\
Pangu-Weather & Embedding dimension: 192; Transformer depths: $(2,6,6,2)$; attention heads: $(6,12,12,6)$; 3D window size: $2\times6\times12$; patch size: $2\times1\times1$ \\
DSFNO & Hidden width: 160; residual blocks: 4; Fourier operator blocks: 2; retained modes: $18\times18$; 2D FFT; upsampling factor: 1; constraint: disabled \\
ModAFNO & Embedding dimension: 512; AFNO depth: 12; frequency blocks: 1; MLP ratio: 2; time embedding: 64-D sinusoidal with a one-layer MLP \\
\midrule
DAGL & Hidden dimension $C_h$: 160; GLC Blocks: 4; DALI heads: 4; local window: $3\times3$; retained spatial frequencies: all; \\
\bottomrule
\end{tabular}
\end{table}

\section{Training and Reproducibility Details}
\label{sec:training_details}

\subsection{Optimization Settings}

Unless otherwise stated, all learning-based models are trained for 30 epochs using the AdamW optimizer with an initial learning rate of $3\times10^{-4}$, $\beta_1=0.9$, $\beta_2=0.95$, and a weight decay of $0.1$. The training objective is the mean squared error between the predicted and target normalized atmospheric fields. The learning rate is linearly warmed up from $10^{-7}$ for the first 100 optimization steps and then decayed to zero following a cosine schedule. We use a per-GPU batch size of 2, resulting in a global batch size of 16 across eight GPUs.

\subsection{Hardware and Software Environment}

All experiments are conducted on a server running Debian GNU/Linux 12, equipped with
two Intel Xeon Silver 4310 CPUs and 1008\,GB of system memory.
Distributed training is performed using Accelerate 0.33.0 on eight NVIDIA A6000 GPUs, each with 48\,GB of memory.
All experiments are implemented in Python 3.10 using PyTorch 2.4.0 and CUDA 12.4, with FP16 mixed precision.

\section{Evaluation Metrics}
\label{sec:evaluation_metrics}

\subsection{Mean Squared Error}

Let $\hat{Y}^{(n)}_{t,c,h,w}$ and $Y^{(n)}_{t,c,h,w}$ denote the predicted and ground-truth values, respectively, for test sample $n$, intermediate time step $t$, channel $c$, latitude index $h$, and longitude index $w$. Both quantities are standardized using the channel-wise mean and standard deviation of the training split. With $N$ test samples, $T=5$ reconstructed time steps, and $C=69$ atmospheric channels, the aggregate mean squared error is
\begin{equation}
\operatorname{MSE}
=
\frac{1}{NTCHW}
\sum_{n=1}^{N}\sum_{t=1}^{T}\sum_{c=1}^{C}
\sum_{h=1}^{H}\sum_{w=1}^{W}
\left(\hat{Y}^{(n)}_{t,c,h,w}-Y^{(n)}_{t,c,h,w}\right)^2.
\end{equation}
A lower MSE indicates a smaller average reconstruction error over all normalized variables and target times.

\subsection{Latitude-Weighted RMSE}

Latitude-weighted RMSE (Lat-RMSE) is the standard RMSE computed on the standardized atmospheric fields, with the squared error at latitude row $h$ weighted by the normalized latitude-area weight $\omega_h$. This weighting accounts for the unequal physical areas represented by grid cells at different latitudes. Let $e^{(n)}_{t,c,h,w}=\hat{Y}^{(n)}_{t,c,h,w}-Y^{(n)}_{t,c,h,w}$. The per-time-step metric is
\begin{equation}
\operatorname{Lat\text{-}RMSE}_{t}
=
\frac{1}{N}\sum_{n=1}^{N}
\sqrt{
\frac{1}{CHW}
\sum_{c=1}^{C}\sum_{h=1}^{H}\sum_{w=1}^{W}
\omega_h\left(e^{(n)}_{t,c,h,w}\right)^2
}.
\end{equation}
Thus, $\operatorname{Lat\text{-}RMSE}_{t}$ measures reconstruction accuracy at each of the five intermediate time steps after averaging over all test samples and atmospheric channels.

\subsection{Variable-Level Evaluation}

Variable-level errors are evaluated after applying the inverse channel-wise standardization to predictions and targets. Let $\tilde{Y}$ denote the inverse-standardized field. For channel $c$ at intermediate time $t$, we compute
\begin{equation}
\operatorname{Lat\text{-}RMSE}^{(t)}_{c}
=
\frac{1}{N}\sum_{n=1}^{N}
\sqrt{
\frac{1}{HW}
\sum_{h=1}^{H}\sum_{w=1}^{W}
\omega_h
\left(
\hat{\tilde{Y}}^{(n)}_{t,c,h,w}
-
\tilde{Y}^{(n)}_{t,c,h,w}
\right)^2
}.
\end{equation}
The main comparison reports the 3~h target because it is temporally farthest from both endpoints and is therefore the most challenging reconstruction position. For pressure-level variables, each variable--level pair is treated as an individual channel.

\section{Additional Results}

\subsection{Complete Variable--Time Results}

Table~\ref{tab:complete_variable_time_results} reports $\operatorname{Lat\text{-}RMSE}^{(t)}_{c}$ for all 69 atmospheric channels at each of the five reconstructed intermediate time steps, where lower values indicate better reconstruction accuracy. The channels are ordered as U, V, Z, T, Q, M10U, M10V, T2M, and MSLP. For the pressure-level variables U, V, Z, T, and Q, the levels are ordered as 50, 100, 150, 200, 250, 300, 400, 500, 600, 700, 850, 925, and 1000.

\begingroup
\centering
\captionof{table}{Complete channel-wise latitude-weighted RMSE at all five reconstructed intermediate time steps. Lower values indicate better performance.}
\label{tab:complete_variable_time_results}
\small
\setlength{\tabcolsep}{1.4pt}
\let\resultendtabular\endtabular
\renewcommand{\endtabular}{\resultendtabular\par}

\begin{tabular}{@{}
    >{\centering\arraybackslash}p{0.13\textwidth}
    >{\centering\arraybackslash}m{0.135\textwidth}
    >{\centering\arraybackslash}m{0.05\textwidth}
    >{\centering\arraybackslash}p{0.09\textwidth}
    >{\centering\arraybackslash}p{0.09\textwidth}
    >{\centering\arraybackslash}p{0.09\textwidth}
    >{\centering\arraybackslash}p{0.09\textwidth}
    >{\centering\arraybackslash}p{0.09\textwidth}
    >{\centering\arraybackslash}p{0.09\textwidth}
    >{\centering\arraybackslash}p{0.09\textwidth}
@{}}

\toprule
\textit{\shortstack{Baseline\\category}}
& \raisebox{0.5\baselineskip}{Method}
& \raisebox{0.5\baselineskip}{Time}
& \shortstack{U50$\downarrow$\\(m/s)}
& \shortstack{U100$\downarrow$\\(m/s)}
& \shortstack{U150$\downarrow$\\(m/s)}
& \shortstack{U200$\downarrow$\\(m/s)}
& \shortstack{U250$\downarrow$\\(m/s)}
& \shortstack{U300$\downarrow$\\(m/s)}
& \shortstack{U400$\downarrow$\\(m/s)}
\\
\midrule

\multirow[c]{4}{=}{%
    \centering\itshape
    \shortstack{Classical frame\\interpolation\\baselines}%
}
& Smoothstep & 1h & 0.695 & 0.663 & 0.743 & 0.915 & 1.151 & 1.249 & 1.141 \\

& Linear & 1h & 0.695 & 0.651 & 0.713 & 0.858 & 1.084 & 1.189 & 1.101 \\

& Horn-Schunck & 1h & 0.695 & 0.645 & 0.697 & 0.821 & 1.016 & 1.102 & 1.012 \\

& TV-L1 & 1h & 0.706 & 0.654 & 0.695 & 0.793 & 0.955 & 1.026 & 0.942 \\

\midrule

\multirow[c]{4}{=}{%
    \centering\itshape
    \shortstack{Generic\\reconstruction\\baselines}%
}
& U-Net & 1h & 0.473 & 0.490 & 0.574 & 0.638 & 0.698 & 0.704 & 0.620 \\

& SimVP & 1h & 0.332 & 0.348 & 0.412 & 0.463 & 0.499 & 0.502 & 0.441 \\

& SwinIR & 1h & 0.280 & 0.306 & 0.360 & 0.391 & 0.405 & 0.401 & 0.359 \\
\end{tabular}
\begin{tabular}{@{}
    >{\centering\arraybackslash}p{0.13\textwidth}
    >{\centering\arraybackslash}m{0.135\textwidth}
    >{\centering\arraybackslash}m{0.05\textwidth}
    >{\centering\arraybackslash}p{0.09\textwidth}
    >{\centering\arraybackslash}p{0.09\textwidth}
    >{\centering\arraybackslash}p{0.09\textwidth}
    >{\centering\arraybackslash}p{0.09\textwidth}
    >{\centering\arraybackslash}p{0.09\textwidth}
    >{\centering\arraybackslash}p{0.09\textwidth}
    >{\centering\arraybackslash}p{0.09\textwidth}
@{}}

\toprule
\textit{\shortstack{Baseline\\category}}
& \raisebox{0.5\baselineskip}{Method}
& \raisebox{0.5\baselineskip}{Time}
& \shortstack{U500$\downarrow$\\(m/s)}
& \shortstack{U600$\downarrow$\\(m/s)}
& \shortstack{U700$\downarrow$\\(m/s)}
& \shortstack{U850$\downarrow$\\(m/s)}
& \shortstack{U925$\downarrow$\\(m/s)}
& \shortstack{U1000$\downarrow$\\(m/s)}
& \shortstack{V50$\downarrow$\\(m/s)}
\\
\midrule

\multirow[c]{4}{=}{%
    \centering\itshape
    \shortstack{Classical frame\\interpolation\\baselines}%
}
& Smoothstep & 1h & 0.925 & 0.763 & 0.669 & 0.643 & 0.673 & 0.496 & 0.643 \\

& Linear & 1h & 0.894 & 0.736 & 0.645 & 0.619 & 0.648 & 0.475 & 0.643 \\

& Horn-Schunck & 1h & 0.826 & 0.687 & 0.607 & 0.583 & 0.608 & 0.453 & 0.644 \\

& TV-L1 & 1h & 0.779 & 0.661 & 0.597 & 0.587 & 0.602 & 0.456 & 0.658 \\

\midrule

\multirow[c]{4}{=}{%
    \centering\itshape
    \shortstack{Generic\\reconstruction\\baselines}%
}
& U-Net & 1h & 0.518 & 0.456 & 0.413 & 0.389 & 0.386 & 0.310 & 0.869 \\

& SimVP & 1h & 0.369 & 0.325 & 0.305 & 0.290 & 0.276 & 0.221 & 0.391 \\

& SwinIR & 1h & 0.308 & 0.276 & 0.265 & 0.256 & 0.245 & 0.198 & 0.309 \\
\end{tabular}

\begin{tabular}{@{}
    >{\centering\arraybackslash}p{0.13\textwidth}
    >{\centering\arraybackslash}m{0.135\textwidth}
    >{\centering\arraybackslash}m{0.05\textwidth}
    >{\centering\arraybackslash}p{0.09\textwidth}
    >{\centering\arraybackslash}p{0.09\textwidth}
    >{\centering\arraybackslash}p{0.09\textwidth}
    >{\centering\arraybackslash}p{0.09\textwidth}
    >{\centering\arraybackslash}p{0.09\textwidth}
    >{\centering\arraybackslash}p{0.09\textwidth}
    >{\centering\arraybackslash}p{0.09\textwidth}
@{}}

\toprule
\textit{\shortstack{Baseline\\category}}
& \raisebox{0.5\baselineskip}{Method}
& \raisebox{0.5\baselineskip}{Time}
& \shortstack{V100$\downarrow$\\(m/s)}
& \shortstack{V150$\downarrow$\\(m/s)}
& \shortstack{V200$\downarrow$\\(m/s)}
& \shortstack{V250$\downarrow$\\(m/s)}
& \shortstack{V300$\downarrow$\\(m/s)}
& \shortstack{V400$\downarrow$\\(m/s)}
& \shortstack{V500$\downarrow$\\(m/s)}
\\
\midrule

\multirow[c]{4}{=}{%
    \centering\itshape
    \shortstack{Classical frame\\interpolation\\baselines}%
}
& Smoothstep & 1h & 0.636 & 0.719 & 0.842 & 0.982 & 1.014 & 0.899 & 0.746 \\

& Linear & 1h & 0.629 & 0.701 & 0.804 & 0.932 & 0.965 & 0.864 & 0.720 \\

& Horn-Schunck & 1h & 0.624 & 0.687 & 0.779 & 0.898 & 0.928 & 0.830 & 0.695 \\

& TV-L1 & 1h & 0.642 & 0.689 & 0.762 & 0.865 & 0.889 & 0.794 & 0.671 \\

\midrule

\multirow[c]{4}{=}{%
    \centering\itshape
    \shortstack{Generic\\reconstruction\\baselines}%
}
& U-Net & 1h & 0.727 & 0.822 & 0.860 & 0.895 & 0.875 & 0.740 & 0.630 \\

& SimVP & 1h & 0.412 & 0.482 & 0.529 & 0.548 & 0.531 & 0.465 & 0.394 \\

& SwinIR & 1h & 0.330 & 0.391 & 0.424 & 0.434 & 0.427 & 0.378 & 0.325 \\
\end{tabular}

\begin{tabular}{@{}
    >{\centering\arraybackslash}p{0.13\textwidth}
    >{\centering\arraybackslash}m{0.135\textwidth}
    >{\centering\arraybackslash}m{0.05\textwidth}
    >{\centering\arraybackslash}p{0.09\textwidth}
    >{\centering\arraybackslash}p{0.09\textwidth}
    >{\centering\arraybackslash}p{0.09\textwidth}
    >{\centering\arraybackslash}p{0.09\textwidth}
    >{\centering\arraybackslash}p{0.09\textwidth}
    >{\centering\arraybackslash}p{0.09\textwidth}
    >{\centering\arraybackslash}p{0.09\textwidth}
@{}}

\toprule
\textit{\shortstack{Baseline\\category}}
& \raisebox{0.5\baselineskip}{Method}
& \raisebox{0.5\baselineskip}{Time}
& \shortstack{V600$\downarrow$\\(m/s)}
& \shortstack{V700$\downarrow$\\(m/s)}
& \shortstack{V850$\downarrow$\\(m/s)}
& \shortstack{V925$\downarrow$\\(m/s)}
& \shortstack{V1000$\downarrow$\\(m/s)}
& \shortstack{Z50$\downarrow$\\($\mathrm{m^2\,s^{-2}}$)}
& \shortstack{Z100$\downarrow$\\($\mathrm{m^2\,s^{-2}}$)}
\\
\midrule

\multirow[c]{4}{=}{%
    \centering\itshape
    \shortstack{Classical frame\\interpolation\\baselines}%
}
& Smoothstep & 1h & 0.641 & 0.579 & 0.557 & 0.576 & 0.448 & 52.50 & 42.90 \\

& Linear & 1h & 0.620 & 0.560 & 0.537 & 0.555 & 0.432 & 52.15 & 41.78 \\

& Horn-Schunck & 1h & 0.601 & 0.546 & 0.528 & 0.542 & 0.421 & 52.14 & 41.76 \\

& TV-L1 & 1h & 0.589 & 0.543 & 0.531 & 0.539 & 0.425 & 52.46 & 42.13 \\

\midrule

\multirow[c]{4}{=}{%
    \centering\itshape
    \shortstack{Generic\\reconstruction\\baselines}%
}
& U-Net & 1h & 0.543 & 0.490 & 0.444 & 0.425 & 0.336 & 195.17 & 161.98 \\

& SimVP & 1h & 0.348 & 0.325 & 0.306 & 0.287 & 0.229 & 48.75 & 44.20 \\

& SwinIR & 1h & 0.291 & 0.276 & 0.265 & 0.253 & 0.204 & 33.28 & 27.16 \\
\end{tabular}

\begin{tabular}{@{}
    >{\centering\arraybackslash}p{0.13\textwidth}
    >{\centering\arraybackslash}m{0.135\textwidth}
    >{\centering\arraybackslash}m{0.05\textwidth}
    >{\centering\arraybackslash}p{0.09\textwidth}
    >{\centering\arraybackslash}p{0.09\textwidth}
    >{\centering\arraybackslash}p{0.09\textwidth}
    >{\centering\arraybackslash}p{0.09\textwidth}
    >{\centering\arraybackslash}p{0.09\textwidth}
    >{\centering\arraybackslash}p{0.09\textwidth}
    >{\centering\arraybackslash}p{0.09\textwidth}
@{}}

\toprule
\textit{\shortstack{Baseline\\category}}
& \raisebox{0.5\baselineskip}{Method}
& \raisebox{0.5\baselineskip}{Time}
& \shortstack{Z150$\downarrow$\\($\mathrm{m^2\,s^{-2}}$)}
& \shortstack{Z200$\downarrow$\\($\mathrm{m^2\,s^{-2}}$)}
& \shortstack{Z250$\downarrow$\\($\mathrm{m^2\,s^{-2}}$)}
& \shortstack{Z300$\downarrow$\\($\mathrm{m^2\,s^{-2}}$)}
& \shortstack{Z400$\downarrow$\\($\mathrm{m^2\,s^{-2}}$)}
& \shortstack{Z500$\downarrow$\\($\mathrm{m^2\,s^{-2}}$)}
& \shortstack{Z600$\downarrow$\\($\mathrm{m^2\,s^{-2}}$)}
\\
\midrule

\multirow[c]{4}{=}{%
    \centering\itshape
    \shortstack{Classical frame\\interpolation\\baselines}%
}
& Smoothstep & 1h & 41.39 & 43.13 & 46.27 & 47.61 & 45.02 & 41.14 & 38.69 \\

& Linear & 1h & 39.12 & 39.19 & 40.87 & 42.07 & 40.98 & 38.61 & 37.15 \\

& Horn-Schunck & 1h & 39.00 & 38.81 & 40.09 & 41.04 & 40.04 & 38.02 & 36.81 \\

& TV-L1 & 1h & 39.29 & 38.83 & 39.68 & 40.32 & 39.40 & 37.76 & 36.83 \\

\midrule

\multirow[c]{4}{=}{%
    \centering\itshape
    \shortstack{Generic\\reconstruction\\baselines}%
}
& U-Net & 1h & 123.66 & 101.20 & 92.12 & 85.76 & 73.17 & 62.72 & 54.89 \\

& SimVP & 1h & 45.32 & 45.28 & 41.78 & 39.66 & 34.34 & 28.81 & 25.13 \\

& SwinIR & 1h & 25.88 & 24.80 & 22.67 & 22.12 & 21.63 & 19.61 & 18.59 \\
\end{tabular}
\begin{tabular}{@{}
    >{\centering\arraybackslash}p{0.13\textwidth}
    >{\centering\arraybackslash}m{0.135\textwidth}
    >{\centering\arraybackslash}m{0.05\textwidth}
    >{\centering\arraybackslash}p{0.09\textwidth}
    >{\centering\arraybackslash}p{0.09\textwidth}
    >{\centering\arraybackslash}p{0.09\textwidth}
    >{\centering\arraybackslash}p{0.09\textwidth}
    >{\centering\arraybackslash}p{0.09\textwidth}
    >{\centering\arraybackslash}p{0.09\textwidth}
    >{\centering\arraybackslash}p{0.09\textwidth}
@{}}

\toprule
\textit{\shortstack{Baseline\\category}}
& \raisebox{0.5\baselineskip}{Method}
& \raisebox{0.5\baselineskip}{Time}
& \shortstack{Z700$\downarrow$\\($\mathrm{m^2\,s^{-2}}$)}
& \shortstack{Z850$\downarrow$\\($\mathrm{m^2\,s^{-2}}$)}
& \shortstack{Z925$\downarrow$\\($\mathrm{m^2\,s^{-2}}$)}
& \shortstack{Z1000$\downarrow$\\($\mathrm{m^2\,s^{-2}}$)}
& \shortstack{T50$\downarrow$\\(K)}
& \shortstack{T100$\downarrow$\\(K)}
& \shortstack{T150$\downarrow$\\(K)}
\\
\midrule

\multirow[c]{4}{=}{%
    \centering\itshape
    \shortstack{Classical frame\\interpolation\\baselines}%
}
& Smoothstep & 1h & 37.73 & 38.40 & 39.57 & 40.89 & 0.358 & 0.259 & 0.231 \\

& Linear & 1h & 36.73 & 37.59 & 38.62 & 39.73 & 0.360 & 0.254 & 0.220 \\

& Horn-Schunck & 1h & 36.49 & 37.35 & 38.36 & 39.45 & 0.358 & 0.252 & 0.213 \\

& TV-L1 & 1h & 36.66 & 37.61 & 38.69 & 39.93 & 0.361 & 0.257 & 0.208 \\

\midrule

\multirow[c]{4}{=}{%
    \centering\itshape
    \shortstack{Generic\\reconstruction\\baselines}%
}
& U-Net & 1h & 50.32 & 41.64 & 37.51 & 35.92 & 0.611 & 0.532 & 0.478 \\

& SimVP & 1h & 22.54 & 19.83 & 19.04 & 18.56 & 0.261 & 0.226 & 0.179 \\

& SwinIR & 1h & 17.83 & 17.40 & 17.41 & 17.48 & 0.223 & 0.177 & 0.145 \\
\end{tabular}

\begin{tabular}{@{}
    >{\centering\arraybackslash}p{0.13\textwidth}
    >{\centering\arraybackslash}m{0.135\textwidth}
    >{\centering\arraybackslash}m{0.05\textwidth}
    >{\centering\arraybackslash}p{0.09\textwidth}
    >{\centering\arraybackslash}p{0.09\textwidth}
    >{\centering\arraybackslash}p{0.09\textwidth}
    >{\centering\arraybackslash}p{0.09\textwidth}
    >{\centering\arraybackslash}p{0.09\textwidth}
    >{\centering\arraybackslash}p{0.09\textwidth}
    >{\centering\arraybackslash}p{0.09\textwidth}
@{}}

\toprule
\textit{\shortstack{Baseline\\category}}
& \raisebox{0.5\baselineskip}{Method}
& \raisebox{0.5\baselineskip}{Time}
& \shortstack{T200$\downarrow$\\(K)}
& \shortstack{T250$\downarrow$\\(K)}
& \shortstack{T300$\downarrow$\\(K)}
& \shortstack{T400$\downarrow$\\(K)}
& \shortstack{T500$\downarrow$\\(K)}
& \shortstack{T600$\downarrow$\\(K)}
& \shortstack{T700$\downarrow$\\(K)}
\\
\midrule

\multirow[c]{4}{=}{%
    \centering\itshape
    \shortstack{Classical frame\\interpolation\\baselines}%
}
& Smoothstep & 1h & 0.271 & 0.260 & 0.229 & 0.230 & 0.236 & 0.232 & 0.230 \\

& Linear & 1h & 0.251 & 0.245 & 0.220 & 0.217 & 0.221 & 0.218 & 0.215 \\

& Horn-Schunck & 1h & 0.238 & 0.232 & 0.209 & 0.205 & 0.209 & 0.207 & 0.207 \\

& TV-L1 & 1h & 0.227 & 0.218 & 0.197 & 0.195 & 0.199 & 0.201 & 0.204 \\

\midrule

\multirow[c]{4}{=}{%
    \centering\itshape
    \shortstack{Generic\\reconstruction\\baselines}%
}
& U-Net & 1h & 0.427 & 0.361 & 0.356 & 0.366 & 0.366 & 0.378 & 0.417 \\

& SimVP & 1h & 0.173 & 0.167 & 0.168 & 0.180 & 0.181 & 0.183 & 0.195 \\

& SwinIR & 1h & 0.146 & 0.135 & 0.132 & 0.143 & 0.144 & 0.146 & 0.153 \\
\end{tabular}

\begin{tabular}{@{}
    >{\centering\arraybackslash}p{0.13\textwidth}
    >{\centering\arraybackslash}m{0.135\textwidth}
    >{\centering\arraybackslash}m{0.05\textwidth}
    >{\centering\arraybackslash}p{0.09\textwidth}
    >{\centering\arraybackslash}p{0.09\textwidth}
    >{\centering\arraybackslash}p{0.09\textwidth}
    >{\centering\arraybackslash}p{0.09\textwidth}
    >{\centering\arraybackslash}p{0.09\textwidth}
    >{\centering\arraybackslash}p{0.09\textwidth}
    >{\centering\arraybackslash}p{0.09\textwidth}
@{}}

\toprule
\textit{\shortstack{Baseline\\category}}
& \raisebox{0.5\baselineskip}{Method}
& \raisebox{0.5\baselineskip}{Time}
& \shortstack{T850$\downarrow$\\(K)}
& \shortstack{T925$\downarrow$\\(K)}
& \shortstack{T1000$\downarrow$\\(K)}
& \shortstack{Q50$\downarrow$\\(g/kg)}
& \shortstack{Q100$\downarrow$\\(g/kg)}
& \shortstack{Q150$\downarrow$\\(g/kg)}
& \shortstack{Q200$\downarrow$\\(g/kg)}
\\
\midrule

\multirow[c]{4}{=}{%
    \centering\itshape
    \shortstack{Classical frame\\interpolation\\baselines}%
}
& Smoothstep & 1h & 0.283 & 0.290 & 0.313 & 6.52e-06 & 4.03e-05 & 4.22e-04 & 2.70e-03 \\

& Linear & 1h & 0.269 & 0.273 & 0.294 & 6.08e-06 & 3.95e-05 & 4.21e-04 & 2.69e-03 \\

& Horn-Schunck & 1h & 0.264 & 0.272 & 0.297 & 6.07e-06 & 3.92e-05 & 4.16e-04 & 2.66e-03 \\

& TV-L1 & 1h & 0.271 & 0.287 & 0.323 & 5.73e-06 & 4.15e-05 & 4.27e-04 & 2.79e-03 \\

\midrule

\multirow[c]{4}{=}{%
    \centering\itshape
    \shortstack{Generic\\reconstruction\\baselines}%
}
& U-Net & 1h & 0.483 & 0.491 & 0.518 & 3.65e-05 & 5.66e-05 & 3.56e-04 & 2.14e-03 \\

& SimVP & 1h & 0.236 & 0.223 & 0.227 & 5.68e-06 & 3.10e-05 & 2.80e-04 & 1.71e-03 \\

& SwinIR & 1h & 0.188 & 0.181 & 0.184 & 4.55e-06 & 2.67e-05 & 2.39e-04 & 1.45e-03 \\
\end{tabular}
\begin{tabular}{@{}
    >{\centering\arraybackslash}p{0.13\textwidth}
    >{\centering\arraybackslash}m{0.135\textwidth}
    >{\centering\arraybackslash}m{0.05\textwidth}
    >{\centering\arraybackslash}p{0.09\textwidth}
    >{\centering\arraybackslash}p{0.09\textwidth}
    >{\centering\arraybackslash}p{0.09\textwidth}
    >{\centering\arraybackslash}p{0.09\textwidth}
    >{\centering\arraybackslash}p{0.09\textwidth}
    >{\centering\arraybackslash}p{0.09\textwidth}
    >{\centering\arraybackslash}p{0.09\textwidth}
@{}}

\toprule
\textit{\shortstack{Baseline\\category}}
& \raisebox{0.5\baselineskip}{Method}
& \raisebox{0.5\baselineskip}{Time}
& \shortstack{Q250$\downarrow$\\(g/kg)}
& \shortstack{Q300$\downarrow$\\(g/kg)}
& \shortstack{Q400$\downarrow$\\(g/kg)}
& \shortstack{Q500$\downarrow$\\(g/kg)}
& \shortstack{Q600$\downarrow$\\(g/kg)}
& \shortstack{Q700$\downarrow$\\(g/kg)}
& \shortstack{Q850$\downarrow$\\(g/kg)}
\\
\midrule

\multirow[c]{4}{=}{%
    \centering\itshape
    \shortstack{Classical frame\\interpolation\\baselines}%
}
& Smoothstep & 1h & 9.00e-03 & 1.95e-02 & 5.43e-02 & 9.92e-02 & 1.42e-01 & 1.89e-01 & 2.32e-01 \\

& Linear & 1h & 8.91e-03 & 1.92e-02 & 5.33e-02 & 9.71e-02 & 1.39e-01 & 1.85e-01 & 2.28e-01 \\

& Horn-Schunck & 1h & 8.76e-03 & 1.87e-02 & 5.16e-02 & 9.36e-02 & 1.34e-01 & 1.78e-01 & 2.24e-01 \\

& TV-L1 & 1h & 9.31e-03 & 1.98e-02 & 5.48e-02 & 1.01e-01 & 1.45e-01 & 1.98e-01 & 2.61e-01 \\

\midrule

\multirow[c]{4}{=}{%
    \centering\itshape
    \shortstack{Generic\\reconstruction\\baselines}%
}
& U-Net & 1h & 6.84e-03 & 1.47e-02 & 4.31e-02 & 7.85e-02 & 1.11e-01 & 1.53e-01 & 2.22e-01 \\

& SimVP & 1h & 5.58e-03 & 1.17e-02 & 3.21e-02 & 5.91e-02 & 8.44e-02 & 1.17e-01 & 1.63e-01 \\

& SwinIR & 1h & 4.73e-03 & 9.98e-03 & 2.76e-02 & 5.09e-02 & 7.32e-02 & 1.00e-01 & 1.38e-01 \\
\end{tabular}
\par\medskip
\begin{tabular}{@{}
    >{\centering\arraybackslash}p{0.13\textwidth}
    >{\centering\arraybackslash}m{0.135\textwidth}
    >{\centering\arraybackslash}m{0.05\textwidth}
    >{\centering\arraybackslash}p{0.09\textwidth}
    >{\centering\arraybackslash}p{0.09\textwidth}
    >{\centering\arraybackslash}p{0.09\textwidth}
    >{\centering\arraybackslash}p{0.09\textwidth}
    >{\centering\arraybackslash}p{0.09\textwidth}
    >{\centering\arraybackslash}p{0.09\textwidth}
    >{\centering\arraybackslash}p{0.09\textwidth}
@{}}

\toprule
\textit{\shortstack{Baseline\\category}}
& \raisebox{0.5\baselineskip}{Method}
& \raisebox{0.5\baselineskip}{Time}
& \shortstack{Q925$\downarrow$\\(g/kg)}
& \shortstack{Q1000$\downarrow$\\(g/kg)}
& \shortstack{M10U$\downarrow$\\(m/s)}
& \shortstack{M10V$\downarrow$\\(m/s)}
& \shortstack{T2M$\downarrow$\\(K)}
& \shortstack{MSLP$\downarrow$\\(Pa)}
& \shortstack{}
\\
\midrule

\multirow[c]{4}{=}{%
    \centering\itshape
    \shortstack{Classical frame\\interpolation\\baselines}%
}
& Smoothstep & 1h & 1.94e-01 & 1.53e-01 & 0.410 & 0.453 & 0.532 & 49.69 & {} \\

& Linear & 1h & 1.90e-01 & 1.48e-01 & 0.396 & 0.435 & 0.524 & 47.95 & {} \\

& Horn-Schunck & 1h & 1.89e-01 & 1.49e-01 & 0.386 & 0.414 & 0.529 & 47.61 & {} \\

& TV-L1 & 1h & 2.18e-01 & 1.78e-01 & 0.389 & 0.414 & 0.562 & 48.21 & {} \\

\midrule

\multirow[c]{4}{=}{%
    \centering\itshape
    \shortstack{Generic\\reconstruction\\baselines}%
}
& U-Net & 1h & 2.26e-01 & 2.45e-01 & 0.304 & 0.282 & 0.679 & 45.59 & {} \\

& SimVP & 1h & 1.53e-01 & 1.23e-01 & 0.208 & 0.201 & 0.394 & 23.15 & {} \\

& SwinIR & 1h & 1.35e-01 & 1.11e-01 & 0.187 & 0.181 & 0.405 & 21.62 & {} \\
\end{tabular}
\begin{tabular}{@{}
    >{\centering\arraybackslash}p{0.13\textwidth}
    >{\centering\arraybackslash}m{0.135\textwidth}
    >{\centering\arraybackslash}m{0.05\textwidth}
    >{\centering\arraybackslash}p{0.09\textwidth}
    >{\centering\arraybackslash}p{0.09\textwidth}
    >{\centering\arraybackslash}p{0.09\textwidth}
    >{\centering\arraybackslash}p{0.09\textwidth}
    >{\centering\arraybackslash}p{0.09\textwidth}
    >{\centering\arraybackslash}p{0.09\textwidth}
    >{\centering\arraybackslash}p{0.09\textwidth}
@{}}

\toprule
\textit{\shortstack{Baseline\\category}}
& \raisebox{0.5\baselineskip}{Method}
& \raisebox{0.5\baselineskip}{Time}
& \shortstack{U50$\downarrow$\\(m/s)}
& \shortstack{U100$\downarrow$\\(m/s)}
& \shortstack{U150$\downarrow$\\(m/s)}
& \shortstack{U200$\downarrow$\\(m/s)}
& \shortstack{U250$\downarrow$\\(m/s)}
& \shortstack{U300$\downarrow$\\(m/s)}
& \shortstack{U400$\downarrow$\\(m/s)}
\\
\midrule

\multirow[c]{4}{=}{%
    \centering\itshape
    \shortstack{Classical frame\\interpolation\\baselines}%
}
& Smoothstep & 2h & 1.113 & 1.040 & 1.140 & 1.379 & 1.744 & 1.915 & 1.770 \\

& Linear & 2h & 1.112 & 1.035 & 1.128 & 1.355 & 1.714 & 1.889 & 1.753 \\

& Horn-Schunck & 2h & 1.110 & 1.023 & 1.098 & 1.289 & 1.594 & 1.732 & 1.588 \\

& TV-L1 & 2h & 1.126 & 1.034 & 1.087 & 1.233 & 1.481 & 1.591 & 1.457 \\

\midrule

\multirow[c]{4}{=}{%
    \centering\itshape
    \shortstack{Generic\\reconstruction\\baselines}%
}
& U-Net & 2h & 0.626 & 0.678 & 0.797 & 0.872 & 0.934 & 0.928 & 0.819 \\

& SimVP & 2h & 0.501 & 0.534 & 0.618 & 0.691 & 0.732 & 0.726 & 0.641 \\

& SwinIR & 2h & 0.426 & 0.451 & 0.512 & 0.556 & 0.571 & 0.566 & 0.507 \\
\end{tabular}
\begin{tabular}{@{}
    >{\centering\arraybackslash}p{0.13\textwidth}
    >{\centering\arraybackslash}m{0.135\textwidth}
    >{\centering\arraybackslash}m{0.05\textwidth}
    >{\centering\arraybackslash}p{0.09\textwidth}
    >{\centering\arraybackslash}p{0.09\textwidth}
    >{\centering\arraybackslash}p{0.09\textwidth}
    >{\centering\arraybackslash}p{0.09\textwidth}
    >{\centering\arraybackslash}p{0.09\textwidth}
    >{\centering\arraybackslash}p{0.09\textwidth}
    >{\centering\arraybackslash}p{0.09\textwidth}
@{}}

\toprule
\textit{\shortstack{Baseline\\category}}
& \raisebox{0.5\baselineskip}{Method}
& \raisebox{0.5\baselineskip}{Time}
& \shortstack{U500$\downarrow$\\(m/s)}
& \shortstack{U600$\downarrow$\\(m/s)}
& \shortstack{U700$\downarrow$\\(m/s)}
& \shortstack{U850$\downarrow$\\(m/s)}
& \shortstack{U925$\downarrow$\\(m/s)}
& \shortstack{U1000$\downarrow$\\(m/s)}
& \shortstack{V50$\downarrow$\\(m/s)}
\\
\midrule

\multirow[c]{4}{=}{%
    \centering\itshape
    \shortstack{Classical frame\\interpolation\\baselines}%
}
& Smoothstep & 2h & 1.436 & 1.180 & 1.032 & 0.994 & 1.043 & 0.764 & 1.021 \\

& Linear & 2h & 1.422 & 1.169 & 1.022 & 0.984 & 1.032 & 0.755 & 1.020 \\

& Horn-Schunck & 2h & 1.295 & 1.076 & 0.950 & 0.912 & 0.953 & 0.710 & 1.020 \\

& TV-L1 & 2h & 1.205 & 1.022 & 0.925 & 0.910 & 0.933 & 0.707 & 1.038 \\

\midrule

\multirow[c]{4}{=}{%
    \centering\itshape
    \shortstack{Generic\\reconstruction\\baselines}%
}
& U-Net & 2h & 0.693 & 0.612 & 0.569 & 0.537 & 0.513 & 0.408 & 0.944 \\

& SimVP & 2h & 0.539 & 0.473 & 0.445 & 0.422 & 0.397 & 0.316 & 0.565 \\

& SwinIR & 2h & 0.433 & 0.388 & 0.372 & 0.363 & 0.346 & 0.281 & 0.451 \\
\end{tabular}

\begin{tabular}{@{}
    >{\centering\arraybackslash}p{0.13\textwidth}
    >{\centering\arraybackslash}m{0.135\textwidth}
    >{\centering\arraybackslash}m{0.05\textwidth}
    >{\centering\arraybackslash}p{0.09\textwidth}
    >{\centering\arraybackslash}p{0.09\textwidth}
    >{\centering\arraybackslash}p{0.09\textwidth}
    >{\centering\arraybackslash}p{0.09\textwidth}
    >{\centering\arraybackslash}p{0.09\textwidth}
    >{\centering\arraybackslash}p{0.09\textwidth}
    >{\centering\arraybackslash}p{0.09\textwidth}
@{}}

\toprule
\textit{\shortstack{Baseline\\category}}
& \raisebox{0.5\baselineskip}{Method}
& \raisebox{0.5\baselineskip}{Time}
& \shortstack{V100$\downarrow$\\(m/s)}
& \shortstack{V150$\downarrow$\\(m/s)}
& \shortstack{V200$\downarrow$\\(m/s)}
& \shortstack{V250$\downarrow$\\(m/s)}
& \shortstack{V300$\downarrow$\\(m/s)}
& \shortstack{V400$\downarrow$\\(m/s)}
& \shortstack{V500$\downarrow$\\(m/s)}
\\
\midrule

\multirow[c]{4}{=}{%
    \centering\itshape
    \shortstack{Classical frame\\interpolation\\baselines}%
}
& Smoothstep & 2h & 0.997 & 1.108 & 1.276 & 1.484 & 1.543 & 1.379 & 1.148 \\

& Linear & 2h & 0.993 & 1.100 & 1.259 & 1.462 & 1.521 & 1.364 & 1.136 \\

& Horn-Schunck & 2h & 0.982 & 1.073 & 1.214 & 1.400 & 1.452 & 1.299 & 1.086 \\

& TV-L1 & 2h & 1.004 & 1.069 & 1.179 & 1.340 & 1.381 & 1.236 & 1.043 \\

\midrule

\multirow[c]{4}{=}{%
    \centering\itshape
    \shortstack{Generic\\reconstruction\\baselines}%
}
& U-Net & 2h & 0.869 & 0.977 & 1.044 & 1.085 & 1.049 & 0.910 & 0.777 \\

& SimVP & 2h & 0.605 & 0.698 & 0.766 & 0.792 & 0.766 & 0.668 & 0.568 \\

& SwinIR & 2h & 0.484 & 0.554 & 0.598 & 0.608 & 0.598 & 0.532 & 0.455 \\
\end{tabular}

\begin{tabular}{@{}
    >{\centering\arraybackslash}p{0.13\textwidth}
    >{\centering\arraybackslash}m{0.135\textwidth}
    >{\centering\arraybackslash}m{0.05\textwidth}
    >{\centering\arraybackslash}p{0.09\textwidth}
    >{\centering\arraybackslash}p{0.09\textwidth}
    >{\centering\arraybackslash}p{0.09\textwidth}
    >{\centering\arraybackslash}p{0.09\textwidth}
    >{\centering\arraybackslash}p{0.09\textwidth}
    >{\centering\arraybackslash}p{0.09\textwidth}
    >{\centering\arraybackslash}p{0.09\textwidth}
@{}}

\toprule
\textit{\shortstack{Baseline\\category}}
& \raisebox{0.5\baselineskip}{Method}
& \raisebox{0.5\baselineskip}{Time}
& \shortstack{V600$\downarrow$\\(m/s)}
& \shortstack{V700$\downarrow$\\(m/s)}
& \shortstack{V850$\downarrow$\\(m/s)}
& \shortstack{V925$\downarrow$\\(m/s)}
& \shortstack{V1000$\downarrow$\\(m/s)}
& \shortstack{Z50$\downarrow$\\($\mathrm{m^2\,s^{-2}}$)}
& \shortstack{Z100$\downarrow$\\($\mathrm{m^2\,s^{-2}}$)}
\\
\midrule

\multirow[c]{4}{=}{%
    \centering\itshape
    \shortstack{Classical frame\\interpolation\\baselines}%
}
& Smoothstep & 2h & 0.987 & 0.891 & 0.857 & 0.887 & 0.687 & 77.04 & 61.93 \\

& Linear & 2h & 0.978 & 0.883 & 0.848 & 0.878 & 0.680 & 77.01 & 61.55 \\

& Horn-Schunck & 2h & 0.938 & 0.852 & 0.826 & 0.848 & 0.657 & 77.00 & 61.50 \\

& TV-L1 & 2h & 0.914 & 0.844 & 0.827 & 0.839 & 0.658 & 77.57 & 62.15 \\

\midrule

\multirow[c]{4}{=}{%
    \centering\itshape
    \shortstack{Generic\\reconstruction\\baselines}%
}
& U-Net & 2h & 0.681 & 0.629 & 0.580 & 0.544 & 0.432 & 193.37 & 161.05 \\

& SimVP & 2h & 0.500 & 0.470 & 0.443 & 0.412 & 0.327 & 50.84 & 44.05 \\

& SwinIR & 2h & 0.410 & 0.390 & 0.377 & 0.357 & 0.288 & 39.96 & 31.39 \\
\end{tabular}

\begin{tabular}{@{}
    >{\centering\arraybackslash}p{0.13\textwidth}
    >{\centering\arraybackslash}m{0.135\textwidth}
    >{\centering\arraybackslash}m{0.05\textwidth}
    >{\centering\arraybackslash}p{0.09\textwidth}
    >{\centering\arraybackslash}p{0.09\textwidth}
    >{\centering\arraybackslash}p{0.09\textwidth}
    >{\centering\arraybackslash}p{0.09\textwidth}
    >{\centering\arraybackslash}p{0.09\textwidth}
    >{\centering\arraybackslash}p{0.09\textwidth}
    >{\centering\arraybackslash}p{0.09\textwidth}
@{}}

\toprule
\textit{\shortstack{Baseline\\category}}
& \raisebox{0.5\baselineskip}{Method}
& \raisebox{0.5\baselineskip}{Time}
& \shortstack{Z150$\downarrow$\\($\mathrm{m^2\,s^{-2}}$)}
& \shortstack{Z200$\downarrow$\\($\mathrm{m^2\,s^{-2}}$)}
& \shortstack{Z250$\downarrow$\\($\mathrm{m^2\,s^{-2}}$)}
& \shortstack{Z300$\downarrow$\\($\mathrm{m^2\,s^{-2}}$)}
& \shortstack{Z400$\downarrow$\\($\mathrm{m^2\,s^{-2}}$)}
& \shortstack{Z500$\downarrow$\\($\mathrm{m^2\,s^{-2}}$)}
& \shortstack{Z600$\downarrow$\\($\mathrm{m^2\,s^{-2}}$)}
\\
\midrule

\multirow[c]{4}{=}{%
    \centering\itshape
    \shortstack{Classical frame\\interpolation\\baselines}%
}
& Smoothstep & 2h & 58.58 & 59.94 & 63.85 & 66.21 & 63.95 & 59.36 & 56.50 \\

& Linear & 2h & 57.69 & 58.29 & 61.57 & 63.88 & 62.32 & 58.39 & 55.96 \\

& Horn-Schunck & 2h & 57.47 & 57.61 & 60.17 & 62.03 & 60.60 & 57.31 & 55.33 \\

& TV-L1 & 2h & 57.98 & 57.65 & 59.45 & 60.76 & 59.46 & 56.85 & 55.38 \\

\midrule

\multirow[c]{4}{=}{%
    \centering\itshape
    \shortstack{Generic\\reconstruction\\baselines}%
}
& U-Net & 2h & 122.66 & 100.26 & 91.08 & 85.34 & 72.14 & 62.10 & 54.38 \\

& SimVP & 2h & 45.49 & 46.00 & 42.47 & 40.00 & 34.80 & 29.18 & 25.34 \\

& SwinIR & 2h & 29.54 & 28.52 & 26.63 & 25.79 & 24.92 & 22.82 & 21.68 \\
\end{tabular}
\begin{tabular}{@{}
    >{\centering\arraybackslash}p{0.13\textwidth}
    >{\centering\arraybackslash}m{0.135\textwidth}
    >{\centering\arraybackslash}m{0.05\textwidth}
    >{\centering\arraybackslash}p{0.09\textwidth}
    >{\centering\arraybackslash}p{0.09\textwidth}
    >{\centering\arraybackslash}p{0.09\textwidth}
    >{\centering\arraybackslash}p{0.09\textwidth}
    >{\centering\arraybackslash}p{0.09\textwidth}
    >{\centering\arraybackslash}p{0.09\textwidth}
    >{\centering\arraybackslash}p{0.09\textwidth}
@{}}

\toprule
\textit{\shortstack{Baseline\\category}}
& \raisebox{0.5\baselineskip}{Method}
& \raisebox{0.5\baselineskip}{Time}
& \shortstack{Z700$\downarrow$\\($\mathrm{m^2\,s^{-2}}$)}
& \shortstack{Z850$\downarrow$\\($\mathrm{m^2\,s^{-2}}$)}
& \shortstack{Z925$\downarrow$\\($\mathrm{m^2\,s^{-2}}$)}
& \shortstack{Z1000$\downarrow$\\($\mathrm{m^2\,s^{-2}}$)}
& \shortstack{T50$\downarrow$\\(K)}
& \shortstack{T100$\downarrow$\\(K)}
& \shortstack{T150$\downarrow$\\(K)}
\\
\midrule

\multirow[c]{4}{=}{%
    \centering\itshape
    \shortstack{Classical frame\\interpolation\\baselines}%
}
& Smoothstep & 2h & 55.59 & 57.06 & 58.96 & 60.99 & 0.568 & 0.402 & 0.348 \\

& Linear & 2h & 55.29 & 56.83 & 58.67 & 60.61 & 0.568 & 0.400 & 0.343 \\

& Horn-Schunck & 2h & 54.85 & 56.40 & 58.18 & 60.09 & 0.565 & 0.394 & 0.328 \\

& TV-L1 & 2h & 55.17 & 56.87 & 58.77 & 60.90 & 0.565 & 0.400 & 0.319 \\

\midrule

\multirow[c]{4}{=}{%
    \centering\itshape
    \shortstack{Generic\\reconstruction\\baselines}%
}
& U-Net & 2h & 49.52 & 41.29 & 37.51 & 36.32 & 0.656 & 0.546 & 0.498 \\

& SimVP & 2h & 22.83 & 20.56 & 20.16 & 20.09 & 0.388 & 0.323 & 0.259 \\

& SwinIR & 2h & 20.97 & 20.68 & 20.87 & 21.26 & 0.341 & 0.266 & 0.211 \\
\end{tabular}

\begin{tabular}{@{}
    >{\centering\arraybackslash}p{0.13\textwidth}
    >{\centering\arraybackslash}m{0.135\textwidth}
    >{\centering\arraybackslash}m{0.05\textwidth}
    >{\centering\arraybackslash}p{0.09\textwidth}
    >{\centering\arraybackslash}p{0.09\textwidth}
    >{\centering\arraybackslash}p{0.09\textwidth}
    >{\centering\arraybackslash}p{0.09\textwidth}
    >{\centering\arraybackslash}p{0.09\textwidth}
    >{\centering\arraybackslash}p{0.09\textwidth}
    >{\centering\arraybackslash}p{0.09\textwidth}
@{}}

\toprule
\textit{\shortstack{Baseline\\category}}
& \raisebox{0.5\baselineskip}{Method}
& \raisebox{0.5\baselineskip}{Time}
& \shortstack{T200$\downarrow$\\(K)}
& \shortstack{T250$\downarrow$\\(K)}
& \shortstack{T300$\downarrow$\\(K)}
& \shortstack{T400$\downarrow$\\(K)}
& \shortstack{T500$\downarrow$\\(K)}
& \shortstack{T600$\downarrow$\\(K)}
& \shortstack{T700$\downarrow$\\(K)}
\\
\midrule

\multirow[c]{4}{=}{%
    \centering\itshape
    \shortstack{Classical frame\\interpolation\\baselines}%
}
& Smoothstep & 2h & 0.400 & 0.393 & 0.352 & 0.347 & 0.355 & 0.349 & 0.345 \\

& Linear & 2h & 0.391 & 0.386 & 0.348 & 0.342 & 0.349 & 0.343 & 0.338 \\

& Horn-Schunck & 2h & 0.368 & 0.362 & 0.327 & 0.320 & 0.326 & 0.323 & 0.323 \\

& TV-L1 & 2h & 0.348 & 0.338 & 0.305 & 0.301 & 0.307 & 0.310 & 0.315 \\

\midrule

\multirow[c]{4}{=}{%
    \centering\itshape
    \shortstack{Generic\\reconstruction\\baselines}%
}
& U-Net & 2h & 0.459 & 0.385 & 0.361 & 0.367 & 0.362 & 0.377 & 0.415 \\

& SimVP & 2h & 0.251 & 0.233 & 0.224 & 0.231 & 0.233 & 0.239 & 0.253 \\

& SwinIR & 2h & 0.207 & 0.191 & 0.185 & 0.195 & 0.196 & 0.201 & 0.214 \\
\end{tabular}

\begin{tabular}{@{}
    >{\centering\arraybackslash}p{0.13\textwidth}
    >{\centering\arraybackslash}m{0.135\textwidth}
    >{\centering\arraybackslash}m{0.05\textwidth}
    >{\centering\arraybackslash}p{0.09\textwidth}
    >{\centering\arraybackslash}p{0.09\textwidth}
    >{\centering\arraybackslash}p{0.09\textwidth}
    >{\centering\arraybackslash}p{0.09\textwidth}
    >{\centering\arraybackslash}p{0.09\textwidth}
    >{\centering\arraybackslash}p{0.09\textwidth}
    >{\centering\arraybackslash}p{0.09\textwidth}
@{}}

\toprule
\textit{\shortstack{Baseline\\category}}
& \raisebox{0.5\baselineskip}{Method}
& \raisebox{0.5\baselineskip}{Time}
& \shortstack{T850$\downarrow$\\(K)}
& \shortstack{T925$\downarrow$\\(K)}
& \shortstack{T1000$\downarrow$\\(K)}
& \shortstack{Q50$\downarrow$\\(g/kg)}
& \shortstack{Q100$\downarrow$\\(g/kg)}
& \shortstack{Q150$\downarrow$\\(g/kg)}
& \shortstack{Q200$\downarrow$\\(g/kg)}
\\
\midrule

\multirow[c]{4}{=}{%
    \centering\itshape
    \shortstack{Classical frame\\interpolation\\baselines}%
}
& Smoothstep & 2h & 0.430 & 0.439 & 0.473 & 9.81e-06 & 6.30e-05 & 6.69e-04 & 4.26e-03 \\

& Linear & 2h & 0.424 & 0.432 & 0.465 & 9.62e-06 & 6.26e-05 & 6.68e-04 & 4.25e-03 \\

& Horn-Schunck & 2h & 0.413 & 0.427 & 0.468 & 9.56e-06 & 6.18e-05 & 6.57e-04 & 4.18e-03 \\

& TV-L1 & 2h & 0.422 & 0.449 & 0.509 & 9.01e-06 & 6.48e-05 & 6.65e-04 & 4.34e-03 \\

\midrule

\multirow[c]{4}{=}{%
    \centering\itshape
    \shortstack{Generic\\reconstruction\\baselines}%
}
& U-Net & 2h & 0.490 & 0.495 & 0.505 & 3.67e-05 & 6.91e-05 & 5.02e-04 & 3.03e-03 \\

& SimVP & 2h & 0.320 & 0.296 & 0.291 & 8.06e-06 & 4.72e-05 & 4.22e-04 & 2.53e-03 \\

& SwinIR & 2h & 0.265 & 0.254 & 0.259 & 6.89e-06 & 3.92e-05 & 3.41e-04 & 2.05e-03 \\
\end{tabular}
\begin{tabular}{@{}
    >{\centering\arraybackslash}p{0.13\textwidth}
    >{\centering\arraybackslash}m{0.135\textwidth}
    >{\centering\arraybackslash}m{0.05\textwidth}
    >{\centering\arraybackslash}p{0.09\textwidth}
    >{\centering\arraybackslash}p{0.09\textwidth}
    >{\centering\arraybackslash}p{0.09\textwidth}
    >{\centering\arraybackslash}p{0.09\textwidth}
    >{\centering\arraybackslash}p{0.09\textwidth}
    >{\centering\arraybackslash}p{0.09\textwidth}
    >{\centering\arraybackslash}p{0.09\textwidth}
@{}}

\toprule
\textit{\shortstack{Baseline\\category}}
& \raisebox{0.5\baselineskip}{Method}
& \raisebox{0.5\baselineskip}{Time}
& \shortstack{Q250$\downarrow$\\(g/kg)}
& \shortstack{Q300$\downarrow$\\(g/kg)}
& \shortstack{Q400$\downarrow$\\(g/kg)}
& \shortstack{Q500$\downarrow$\\(g/kg)}
& \shortstack{Q600$\downarrow$\\(g/kg)}
& \shortstack{Q700$\downarrow$\\(g/kg)}
& \shortstack{Q850$\downarrow$\\(g/kg)}
\\
\midrule

\multirow[c]{4}{=}{%
    \centering\itshape
    \shortstack{Classical frame\\interpolation\\baselines}%
}
& Smoothstep & 2h & 1.40e-02 & 3.00e-02 & 8.37e-02 & 1.53e-01 & 2.21e-01 & 2.94e-01 & 3.62e-01 \\

& Linear & 2h & 1.40e-02 & 2.99e-02 & 8.32e-02 & 1.52e-01 & 2.19e-01 & 2.92e-01 & 3.60e-01 \\

& Horn-Schunck & 2h & 1.37e-02 & 2.90e-02 & 7.99e-02 & 1.45e-01 & 2.08e-01 & 2.78e-01 & 3.51e-01 \\

& TV-L1 & 2h & 1.44e-02 & 3.04e-02 & 8.42e-02 & 1.56e-01 & 2.24e-01 & 3.07e-01 & 4.06e-01 \\

\midrule

\multirow[c]{4}{=}{%
    \centering\itshape
    \shortstack{Generic\\reconstruction\\baselines}%
}
& U-Net & 2h & 9.72e-03 & 2.07e-02 & 5.84e-02 & 1.07e-01 & 1.52e-01 & 2.09e-01 & 3.02e-01 \\

& SimVP & 2h & 8.18e-03 & 1.71e-02 & 4.69e-02 & 8.67e-02 & 1.24e-01 & 1.72e-01 & 2.39e-01 \\

& SwinIR & 2h & 6.62e-03 & 1.39e-02 & 3.85e-02 & 7.17e-02 & 1.04e-01 & 1.43e-01 & 1.99e-01 \\
\end{tabular}
\par\medskip
\begin{tabular}{@{}
    >{\centering\arraybackslash}p{0.13\textwidth}
    >{\centering\arraybackslash}m{0.135\textwidth}
    >{\centering\arraybackslash}m{0.05\textwidth}
    >{\centering\arraybackslash}p{0.09\textwidth}
    >{\centering\arraybackslash}p{0.09\textwidth}
    >{\centering\arraybackslash}p{0.09\textwidth}
    >{\centering\arraybackslash}p{0.09\textwidth}
    >{\centering\arraybackslash}p{0.09\textwidth}
    >{\centering\arraybackslash}p{0.09\textwidth}
    >{\centering\arraybackslash}p{0.09\textwidth}
@{}}

\toprule
\textit{\shortstack{Baseline\\category}}
& \raisebox{0.5\baselineskip}{Method}
& \raisebox{0.5\baselineskip}{Time}
& \shortstack{Q925$\downarrow$\\(g/kg)}
& \shortstack{Q1000$\downarrow$\\(g/kg)}
& \shortstack{M10U$\downarrow$\\(m/s)}
& \shortstack{M10V$\downarrow$\\(m/s)}
& \shortstack{T2M$\downarrow$\\(K)}
& \shortstack{MSLP$\downarrow$\\(Pa)}
& \shortstack{}
\\
\midrule

\multirow[c]{4}{=}{%
    \centering\itshape
    \shortstack{Classical frame\\interpolation\\baselines}%
}
& Smoothstep & 2h & 2.99e-01 & 2.32e-01 & 0.631 & 0.700 & 0.758 & 73.63 & {} \\

& Linear & 2h & 2.97e-01 & 2.30e-01 & 0.625 & 0.692 & 0.748 & 73.03 & {} \\

& Horn-Schunck & 2h & 2.94e-01 & 2.30e-01 & 0.602 & 0.649 & 0.757 & 72.40 & {} \\

& TV-L1 & 2h & 3.37e-01 & 2.76e-01 & 0.602 & 0.642 & 0.813 & 73.41 & {} \\

\midrule

\multirow[c]{4}{=}{%
    \centering\itshape
    \shortstack{Generic\\reconstruction\\baselines}%
}
& U-Net & 2h & 2.80e-01 & 2.35e-01 & 0.390 & 0.369 & 0.654 & 46.11 & {} \\

& SimVP & 2h & 2.25e-01 & 1.71e-01 & 0.297 & 0.288 & 0.458 & 25.11 & {} \\

& SwinIR & 2h & 1.94e-01 & 1.57e-01 & 0.263 & 0.256 & 0.472 & 26.36 & {} \\
\end{tabular}
\begin{tabular}{@{}
    >{\centering\arraybackslash}p{0.13\textwidth}
    >{\centering\arraybackslash}m{0.135\textwidth}
    >{\centering\arraybackslash}m{0.05\textwidth}
    >{\centering\arraybackslash}p{0.09\textwidth}
    >{\centering\arraybackslash}p{0.09\textwidth}
    >{\centering\arraybackslash}p{0.09\textwidth}
    >{\centering\arraybackslash}p{0.09\textwidth}
    >{\centering\arraybackslash}p{0.09\textwidth}
    >{\centering\arraybackslash}p{0.09\textwidth}
    >{\centering\arraybackslash}p{0.09\textwidth}
@{}}

\toprule
\textit{\shortstack{Baseline\\category}}
& \raisebox{0.5\baselineskip}{Method}
& \raisebox{0.5\baselineskip}{Time}
& \shortstack{U50$\downarrow$\\(m/s)}
& \shortstack{U100$\downarrow$\\(m/s)}
& \shortstack{U150$\downarrow$\\(m/s)}
& \shortstack{U200$\downarrow$\\(m/s)}
& \shortstack{U250$\downarrow$\\(m/s)}
& \shortstack{U300$\downarrow$\\(m/s)}
& \shortstack{U400$\downarrow$\\(m/s)}
\\
\midrule

\multirow[c]{4}{=}{%
    \centering\itshape
    \shortstack{Classical frame\\interpolation\\baselines}%
}
& Smoothstep & 3h & 1.250 & 1.162 & 1.263 & 1.517 & 1.920 & 2.118 & 1.966 \\

& Linear & 3h & 1.250 & 1.162 & 1.263 & 1.517 & 1.920 & 2.118 & 1.966 \\

& Horn-Schunck & 3h & 1.247 & 1.147 & 1.229 & 1.441 & 1.780 & 1.934 & 1.772 \\

& TV-L1 & 3h & 1.265 & 1.159 & 1.214 & 1.375 & 1.650 & 1.770 & 1.620 \\

\midrule

\multirow[c]{4}{=}{%
    \centering\itshape
    \shortstack{Generic\\reconstruction\\baselines}%
}
& U-Net & 3h & 0.676 & 0.749 & 0.875 & 0.952 & 1.014 & 1.004 & 0.888 \\

& SimVP & 3h & 0.550 & 0.604 & 0.687 & 0.768 & 0.812 & 0.802 & 0.714 \\

& SwinIR & 3h & 0.463 & 0.504 & 0.564 & 0.610 & 0.628 & 0.620 & 0.557 \\
\end{tabular}
\begin{tabular}{@{}
    >{\centering\arraybackslash}p{0.13\textwidth}
    >{\centering\arraybackslash}m{0.135\textwidth}
    >{\centering\arraybackslash}m{0.05\textwidth}
    >{\centering\arraybackslash}p{0.09\textwidth}
    >{\centering\arraybackslash}p{0.09\textwidth}
    >{\centering\arraybackslash}p{0.09\textwidth}
    >{\centering\arraybackslash}p{0.09\textwidth}
    >{\centering\arraybackslash}p{0.09\textwidth}
    >{\centering\arraybackslash}p{0.09\textwidth}
    >{\centering\arraybackslash}p{0.09\textwidth}
@{}}

\toprule
\textit{\shortstack{Baseline\\category}}
& \raisebox{0.5\baselineskip}{Method}
& \raisebox{0.5\baselineskip}{Time}
& \shortstack{U500$\downarrow$\\(m/s)}
& \shortstack{U600$\downarrow$\\(m/s)}
& \shortstack{U700$\downarrow$\\(m/s)}
& \shortstack{U850$\downarrow$\\(m/s)}
& \shortstack{U925$\downarrow$\\(m/s)}
& \shortstack{U1000$\downarrow$\\(m/s)}
& \shortstack{V50$\downarrow$\\(m/s)}
\\
\midrule

\multirow[c]{4}{=}{%
    \centering\itshape
    \shortstack{Classical frame\\interpolation\\baselines}%
}
& Smoothstep & 3h & 1.594 & 1.310 & 1.146 & 1.104 & 1.159 & 0.848 & 1.143 \\

& Linear & 3h & 1.594 & 1.310 & 1.146 & 1.104 & 1.159 & 0.848 & 1.143 \\

& Horn-Schunck & 3h & 1.445 & 1.201 & 1.061 & 1.019 & 1.064 & 0.793 & 1.142 \\

& TV-L1 & 3h & 1.340 & 1.138 & 1.030 & 1.013 & 1.039 & 0.788 & 1.161 \\

\midrule

\multirow[c]{4}{=}{%
    \centering\itshape
    \shortstack{Generic\\reconstruction\\baselines}%
}
& U-Net & 3h & 0.755 & 0.668 & 0.624 & 0.589 & 0.559 & 0.444 & 0.988 \\

& SimVP & 3h & 0.602 & 0.527 & 0.493 & 0.468 & 0.438 & 0.350 & 0.619 \\

& SwinIR & 3h & 0.475 & 0.425 & 0.408 & 0.397 & 0.377 & 0.307 & 0.491 \\
\end{tabular}

\begin{tabular}{@{}
    >{\centering\arraybackslash}p{0.13\textwidth}
    >{\centering\arraybackslash}m{0.135\textwidth}
    >{\centering\arraybackslash}m{0.05\textwidth}
    >{\centering\arraybackslash}p{0.09\textwidth}
    >{\centering\arraybackslash}p{0.09\textwidth}
    >{\centering\arraybackslash}p{0.09\textwidth}
    >{\centering\arraybackslash}p{0.09\textwidth}
    >{\centering\arraybackslash}p{0.09\textwidth}
    >{\centering\arraybackslash}p{0.09\textwidth}
    >{\centering\arraybackslash}p{0.09\textwidth}
@{}}

\toprule
\textit{\shortstack{Baseline\\category}}
& \raisebox{0.5\baselineskip}{Method}
& \raisebox{0.5\baselineskip}{Time}
& \shortstack{V100$\downarrow$\\(m/s)}
& \shortstack{V150$\downarrow$\\(m/s)}
& \shortstack{V200$\downarrow$\\(m/s)}
& \shortstack{V250$\downarrow$\\(m/s)}
& \shortstack{V300$\downarrow$\\(m/s)}
& \shortstack{V400$\downarrow$\\(m/s)}
& \shortstack{V500$\downarrow$\\(m/s)}
\\
\midrule

\multirow[c]{4}{=}{%
    \centering\itshape
    \shortstack{Classical frame\\interpolation\\baselines}%
}
& Smoothstep & 3h & 1.112 & 1.229 & 1.405 & 1.633 & 1.701 & 1.526 & 1.271 \\

& Linear & 3h & 1.112 & 1.229 & 1.405 & 1.633 & 1.701 & 1.526 & 1.271 \\

& Horn-Schunck & 3h & 1.098 & 1.198 & 1.353 & 1.561 & 1.620 & 1.450 & 1.212 \\

& TV-L1 & 3h & 1.122 & 1.190 & 1.312 & 1.492 & 1.540 & 1.377 & 1.163 \\

\midrule

\multirow[c]{4}{=}{%
    \centering\itshape
    \shortstack{Generic\\reconstruction\\baselines}%
}
& U-Net & 3h & 0.931 & 1.044 & 1.117 & 1.161 & 1.116 & 0.975 & 0.833 \\

& SimVP & 3h & 0.672 & 0.769 & 0.840 & 0.870 & 0.844 & 0.737 & 0.628 \\

& SwinIR & 3h & 0.537 & 0.605 & 0.652 & 0.662 & 0.649 & 0.580 & 0.496 \\
\end{tabular}

\begin{tabular}{@{}
    >{\centering\arraybackslash}p{0.13\textwidth}
    >{\centering\arraybackslash}m{0.135\textwidth}
    >{\centering\arraybackslash}m{0.05\textwidth}
    >{\centering\arraybackslash}p{0.09\textwidth}
    >{\centering\arraybackslash}p{0.09\textwidth}
    >{\centering\arraybackslash}p{0.09\textwidth}
    >{\centering\arraybackslash}p{0.09\textwidth}
    >{\centering\arraybackslash}p{0.09\textwidth}
    >{\centering\arraybackslash}p{0.09\textwidth}
    >{\centering\arraybackslash}p{0.09\textwidth}
@{}}

\toprule
\textit{\shortstack{Baseline\\category}}
& \raisebox{0.5\baselineskip}{Method}
& \raisebox{0.5\baselineskip}{Time}
& \shortstack{V600$\downarrow$\\(m/s)}
& \shortstack{V700$\downarrow$\\(m/s)}
& \shortstack{V850$\downarrow$\\(m/s)}
& \shortstack{V925$\downarrow$\\(m/s)}
& \shortstack{V1000$\downarrow$\\(m/s)}
& \shortstack{Z50$\downarrow$\\($\mathrm{m^2\,s^{-2}}$)}
& \shortstack{Z100$\downarrow$\\($\mathrm{m^2\,s^{-2}}$)}
\\
\midrule

\multirow[c]{4}{=}{%
    \centering\itshape
    \shortstack{Classical frame\\interpolation\\baselines}%
}
& Smoothstep & 3h & 1.093 & 0.988 & 0.950 & 0.984 & 0.762 & 86.38 & 69.08 \\

& Linear & 3h & 1.093 & 0.988 & 0.950 & 0.984 & 0.762 & 86.38 & 69.08 \\

& Horn-Schunck & 3h & 1.047 & 0.951 & 0.923 & 0.949 & 0.734 & 86.36 & 69.02 \\

& TV-L1 & 3h & 1.019 & 0.941 & 0.923 & 0.936 & 0.733 & 87.03 & 69.77 \\

\midrule

\multirow[c]{4}{=}{%
    \centering\itshape
    \shortstack{Generic\\reconstruction\\baselines}%
}
& U-Net & 3h & 0.733 & 0.681 & 0.631 & 0.588 & 0.466 & 193.34 & 161.37 \\

& SimVP & 3h & 0.552 & 0.519 & 0.488 & 0.453 & 0.360 & 52.39 & 45.10 \\

& SwinIR & 3h & 0.446 & 0.426 & 0.413 & 0.388 & 0.314 & 42.94 & 33.46 \\
\end{tabular}

\begin{tabular}{@{}
    >{\centering\arraybackslash}p{0.13\textwidth}
    >{\centering\arraybackslash}m{0.135\textwidth}
    >{\centering\arraybackslash}m{0.05\textwidth}
    >{\centering\arraybackslash}p{0.09\textwidth}
    >{\centering\arraybackslash}p{0.09\textwidth}
    >{\centering\arraybackslash}p{0.09\textwidth}
    >{\centering\arraybackslash}p{0.09\textwidth}
    >{\centering\arraybackslash}p{0.09\textwidth}
    >{\centering\arraybackslash}p{0.09\textwidth}
    >{\centering\arraybackslash}p{0.09\textwidth}
@{}}

\toprule
\textit{\shortstack{Baseline\\category}}
& \raisebox{0.5\baselineskip}{Method}
& \raisebox{0.5\baselineskip}{Time}
& \shortstack{Z150$\downarrow$\\($\mathrm{m^2\,s^{-2}}$)}
& \shortstack{Z200$\downarrow$\\($\mathrm{m^2\,s^{-2}}$)}
& \shortstack{Z250$\downarrow$\\($\mathrm{m^2\,s^{-2}}$)}
& \shortstack{Z300$\downarrow$\\($\mathrm{m^2\,s^{-2}}$)}
& \shortstack{Z400$\downarrow$\\($\mathrm{m^2\,s^{-2}}$)}
& \shortstack{Z500$\downarrow$\\($\mathrm{m^2\,s^{-2}}$)}
& \shortstack{Z600$\downarrow$\\($\mathrm{m^2\,s^{-2}}$)}
\\
\midrule

\multirow[c]{4}{=}{%
    \centering\itshape
    \shortstack{Classical frame\\interpolation\\baselines}%
}
& Smoothstep & 3h & 64.80 & 65.54 & 69.30 & 71.98 & 70.29 & 65.88 & 63.13 \\

& Linear & 3h & 64.80 & 65.54 & 69.30 & 71.98 & 70.29 & 65.88 & 63.13 \\

& Horn-Schunck & 3h & 64.54 & 64.75 & 67.70 & 69.85 & 68.30 & 64.62 & 62.40 \\

& TV-L1 & 3h & 65.12 & 64.81 & 66.89 & 68.42 & 67.01 & 64.10 & 62.46 \\

\midrule

\multirow[c]{4}{=}{%
    \centering\itshape
    \shortstack{Generic\\reconstruction\\baselines}%
}
& U-Net & 3h & 123.65 & 102.03 & 91.77 & 86.07 & 72.76 & 62.56 & 54.97 \\

& SimVP & 3h & 46.11 & 46.37 & 43.03 & 40.99 & 35.60 & 30.11 & 26.23 \\

& SwinIR & 3h & 31.36 & 30.36 & 28.50 & 27.58 & 26.61 & 24.37 & 23.15 \\
\end{tabular}
\begin{tabular}{@{}
    >{\centering\arraybackslash}p{0.13\textwidth}
    >{\centering\arraybackslash}m{0.135\textwidth}
    >{\centering\arraybackslash}m{0.05\textwidth}
    >{\centering\arraybackslash}p{0.09\textwidth}
    >{\centering\arraybackslash}p{0.09\textwidth}
    >{\centering\arraybackslash}p{0.09\textwidth}
    >{\centering\arraybackslash}p{0.09\textwidth}
    >{\centering\arraybackslash}p{0.09\textwidth}
    >{\centering\arraybackslash}p{0.09\textwidth}
    >{\centering\arraybackslash}p{0.09\textwidth}
@{}}

\toprule
\textit{\shortstack{Baseline\\category}}
& \raisebox{0.5\baselineskip}{Method}
& \raisebox{0.5\baselineskip}{Time}
& \shortstack{Z700$\downarrow$\\($\mathrm{m^2\,s^{-2}}$)}
& \shortstack{Z850$\downarrow$\\($\mathrm{m^2\,s^{-2}}$)}
& \shortstack{Z925$\downarrow$\\($\mathrm{m^2\,s^{-2}}$)}
& \shortstack{Z1000$\downarrow$\\($\mathrm{m^2\,s^{-2}}$)}
& \shortstack{T50$\downarrow$\\(K)}
& \shortstack{T100$\downarrow$\\(K)}
& \shortstack{T150$\downarrow$\\(K)}
\\
\midrule

\multirow[c]{4}{=}{%
    \centering\itshape
    \shortstack{Classical frame\\interpolation\\baselines}%
}
& Smoothstep & 3h & 62.35 & 64.05 & 66.12 & 68.32 & 0.635 & 0.446 & 0.381 \\

& Linear & 3h & 62.35 & 64.05 & 66.12 & 68.32 & 0.635 & 0.446 & 0.381 \\

& Horn-Schunck & 3h & 61.85 & 63.56 & 65.57 & 67.71 & 0.631 & 0.439 & 0.365 \\

& TV-L1 & 3h & 62.22 & 64.11 & 66.23 & 68.64 & 0.630 & 0.446 & 0.353 \\

\midrule

\multirow[c]{4}{=}{%
    \centering\itshape
    \shortstack{Generic\\reconstruction\\baselines}%
}
& U-Net & 3h & 50.03 & 41.86 & 38.24 & 37.23 & 0.682 & 0.560 & 0.509 \\

& SimVP & 3h & 23.67 & 21.50 & 21.21 & 21.34 & 0.427 & 0.360 & 0.285 \\

& SwinIR & 3h & 22.46 & 22.16 & 22.38 & 22.84 & 0.373 & 0.297 & 0.230 \\
\end{tabular}

\begin{tabular}{@{}
    >{\centering\arraybackslash}p{0.13\textwidth}
    >{\centering\arraybackslash}m{0.135\textwidth}
    >{\centering\arraybackslash}m{0.05\textwidth}
    >{\centering\arraybackslash}p{0.09\textwidth}
    >{\centering\arraybackslash}p{0.09\textwidth}
    >{\centering\arraybackslash}p{0.09\textwidth}
    >{\centering\arraybackslash}p{0.09\textwidth}
    >{\centering\arraybackslash}p{0.09\textwidth}
    >{\centering\arraybackslash}p{0.09\textwidth}
    >{\centering\arraybackslash}p{0.09\textwidth}
@{}}

\toprule
\textit{\shortstack{Baseline\\category}}
& \raisebox{0.5\baselineskip}{Method}
& \raisebox{0.5\baselineskip}{Time}
& \shortstack{T200$\downarrow$\\(K)}
& \shortstack{T250$\downarrow$\\(K)}
& \shortstack{T300$\downarrow$\\(K)}
& \shortstack{T400$\downarrow$\\(K)}
& \shortstack{T500$\downarrow$\\(K)}
& \shortstack{T600$\downarrow$\\(K)}
& \shortstack{T700$\downarrow$\\(K)}
\\
\midrule

\multirow[c]{4}{=}{%
    \centering\itshape
    \shortstack{Classical frame\\interpolation\\baselines}%
}
& Smoothstep & 3h & 0.436 & 0.432 & 0.389 & 0.382 & 0.390 & 0.383 & 0.378 \\

& Linear & 3h & 0.436 & 0.432 & 0.389 & 0.382 & 0.390 & 0.383 & 0.378 \\

& Horn-Schunck & 3h & 0.409 & 0.404 & 0.365 & 0.357 & 0.364 & 0.360 & 0.360 \\

& TV-L1 & 3h & 0.387 & 0.376 & 0.339 & 0.334 & 0.342 & 0.345 & 0.351 \\

\midrule

\multirow[c]{4}{=}{%
    \centering\itshape
    \shortstack{Generic\\reconstruction\\baselines}%
}
& U-Net & 3h & 0.475 & 0.398 & 0.367 & 0.372 & 0.365 & 0.381 & 0.419 \\

& SimVP & 3h & 0.275 & 0.254 & 0.243 & 0.249 & 0.251 & 0.258 & 0.273 \\

& SwinIR & 3h & 0.223 & 0.207 & 0.200 & 0.211 & 0.212 & 0.218 & 0.233 \\
\end{tabular}

\begin{tabular}{@{}
    >{\centering\arraybackslash}p{0.13\textwidth}
    >{\centering\arraybackslash}m{0.135\textwidth}
    >{\centering\arraybackslash}m{0.05\textwidth}
    >{\centering\arraybackslash}p{0.09\textwidth}
    >{\centering\arraybackslash}p{0.09\textwidth}
    >{\centering\arraybackslash}p{0.09\textwidth}
    >{\centering\arraybackslash}p{0.09\textwidth}
    >{\centering\arraybackslash}p{0.09\textwidth}
    >{\centering\arraybackslash}p{0.09\textwidth}
    >{\centering\arraybackslash}p{0.09\textwidth}
@{}}

\toprule
\textit{\shortstack{Baseline\\category}}
& \raisebox{0.5\baselineskip}{Method}
& \raisebox{0.5\baselineskip}{Time}
& \shortstack{T850$\downarrow$\\(K)}
& \shortstack{T925$\downarrow$\\(K)}
& \shortstack{T1000$\downarrow$\\(K)}
& \shortstack{Q50$\downarrow$\\(g/kg)}
& \shortstack{Q100$\downarrow$\\(g/kg)}
& \shortstack{Q150$\downarrow$\\(g/kg)}
& \shortstack{Q200$\downarrow$\\(g/kg)}
\\
\midrule

\multirow[c]{4}{=}{%
    \centering\itshape
    \shortstack{Classical frame\\interpolation\\baselines}%
}
& Smoothstep & 3h & 0.475 & 0.484 & 0.522 & 1.08e-05 & 7.02e-05 & 7.48e-04 & 4.75e-03 \\

& Linear & 3h & 0.475 & 0.484 & 0.522 & 1.08e-05 & 7.02e-05 & 7.48e-04 & 4.75e-03 \\

& Horn-Schunck & 3h & 0.462 & 0.478 & 0.525 & 1.07e-05 & 6.92e-05 & 7.35e-04 & 4.67e-03 \\

& TV-L1 & 3h & 0.470 & 0.503 & 0.570 & 1.01e-05 & 7.24e-05 & 7.41e-04 & 4.83e-03 \\

\midrule

\multirow[c]{4}{=}{%
    \centering\itshape
    \shortstack{Generic\\reconstruction\\baselines}%
}
& U-Net & 3h & 0.498 & 0.500 & 0.505 & 3.69e-05 & 7.41e-05 & 5.50e-04 & 3.31e-03 \\

& SimVP & 3h & 0.350 & 0.322 & 0.314 & 8.97e-06 & 5.22e-05 & 4.67e-04 & 2.78e-03 \\

& SwinIR & 3h & 0.290 & 0.276 & 0.281 & 7.60e-06 & 4.29e-05 & 3.69e-04 & 2.20e-03 \\
\end{tabular}%

\endgroup

\bibliographystyle{aaai2027}
\bibliography{appendix}